\documentclass[10pt,twocolumn,letterpaper]{article}
\usepackage[letterpaper,top=.88in,bottom=.98in,left=.875in,right=.875in,columnsep=.31in]{geometry}
\usepackage{times,amsmath,amssymb,booktabs,graphicx,xcolor,microtype,caption}
\usepackage{cite}
\definecolor{accent}{HTML}{006F6D}
\definecolor{link}{HTML}{304F93}
\usepackage[colorlinks=true,citecolor=link,linkcolor=link,urlcolor=link,pdfauthor={Jiacheng Zuo, Xiaoyun Dong, Jianping Wang},pdftitle={FORA - Allocating Gaussians Across Time for Feed-Forward Driving Scene Reconstruction}]{hyperref}
\newcommand{\gain}[1]{{\color{accent}\bfseries #1}}
\newcommand{\para}[1]{\par\vspace{2pt}\noindent\textbf{#1.}\enspace}
\newcommand{\ud}{\ensuremath{\uparrow}}
\newcommand{\dd}{\ensuremath{\downarrow}}
\newcommand{\dps}{\ensuremath{\Delta\mathrm{PSNR}}}

\title{\vspace{-1.3em}\bfseries\Large FORA: Allocating Gaussians Across Time for\\Feed-Forward Driving Scene Reconstruction\vspace{-11pt}}
\newcommand{\cofirst}{\textsuperscript{*}}
\newcommand{\bylinecell}[1]{\makebox[.321\textwidth][c]{#1}}
\newcommand{\bylinemail}[1]{\bylinecell{\small\href{mailto:#1}{#1}}}
\author{%
  \bylinecell{Jiacheng Zuo\cofirst}%
  \bylinecell{Xiaoyun Dong\cofirst}%
  \bylinecell{Jianping Wang}\\[-2pt]
  \bylinemail{jiachezuo3-c@my.cityu.edu.hk}%
  \bylinemail{xiaodong8-c@my.cityu.edu.hk}%
  \bylinemail{jianwang@cityu.edu.hk}\\[-3pt]
  {\small\cofirst\,These authors contributed equally.}%
}
\date{}
\makeatletter
\renewcommand\section{\@startsection{section}{1}{\z@}{-11pt plus -2pt minus -2pt}{5pt plus 1pt}{\normalfont\large\bfseries}}
\renewcommand\subsection{\@startsection{subsection}{2}{\z@}{-9pt plus -2pt minus -2pt}{4pt plus 1pt}{\normalfont\normalsize\bfseries}}
\makeatother
\begin{document}
\raggedbottom
\makeatletter
\twocolumn[{\begin{@twocolumnfalse}
\maketitle
\vspace{-23pt}
\noindent\begin{minipage}{\textwidth}\centering
\includegraphics[width=\linewidth]{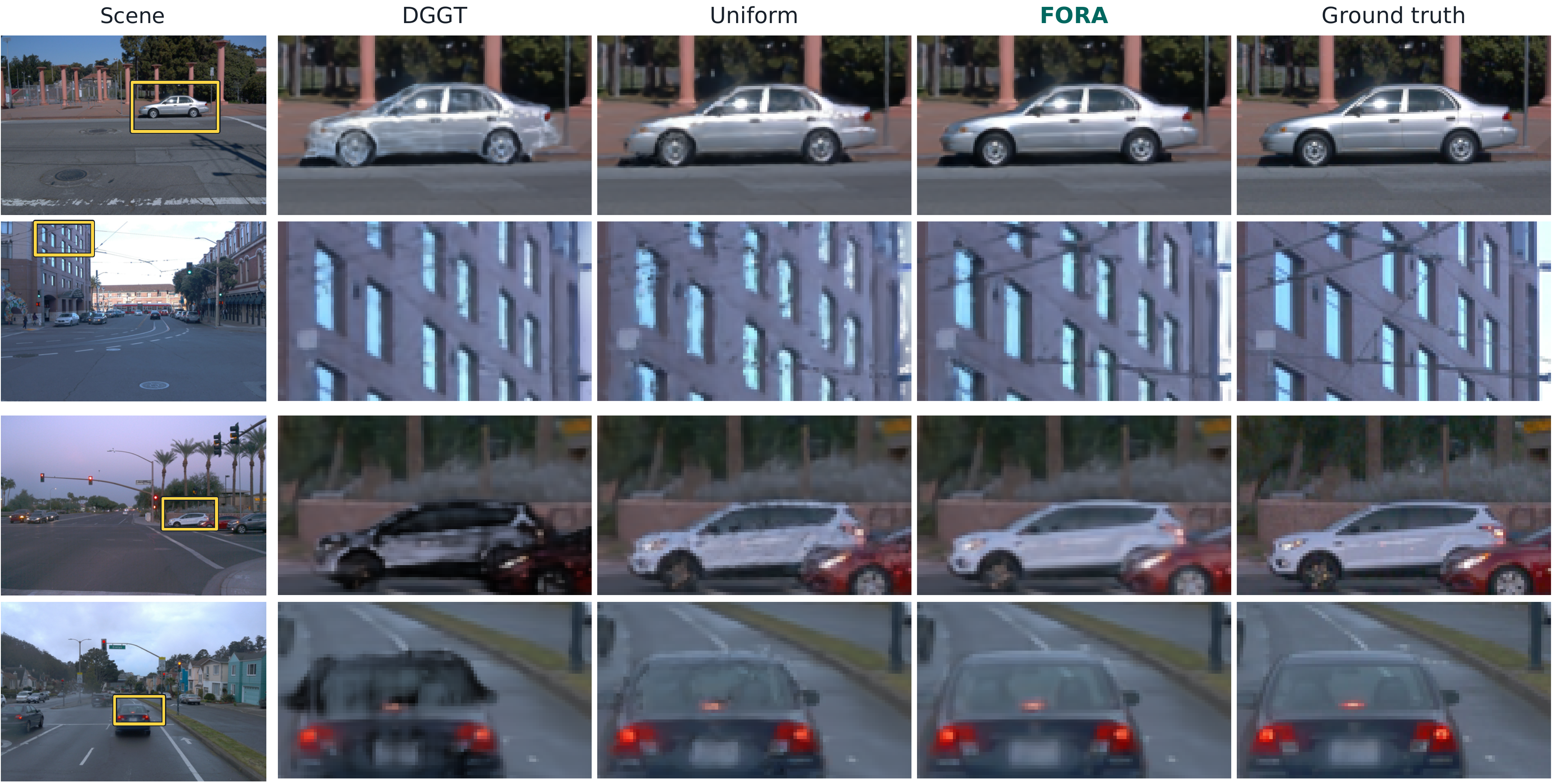}
\captionsetup{hypcap=false}
\captionof{figure}{\textbf{Where does placement help?} Selected Waymo reconstructions (top two) and held-out interpolations (bottom two). Uniform and FORA share trained candidates and select the same number of foreground Gaussians. DGGT is the original model.}
\label{fig:teaser}
\end{minipage}\vspace{13pt}
\end{@twocolumnfalse}}]
\makeatother
\noindent{\large\bfseries Abstract}\par\vspace{4pt}\noindent\itshape
A driving camera may observe the same stretch of road in every frame but glimpse a vehicle boundary only briefly. Assigning one Gaussian to each image pixel ties the representation to how often a surface is seen. We introduce FORA, which shares a foreground Gaussian budget across a video window. A preview localizes errors in the source images. Depth-consistent reprojection estimates how much evidence other frames provide for each location. A joint ranking then selects extra primitives at diminishing marginal utility. Integrated into four feed-forward models, FORA improves reconstruction by 0.80--3.57\,dB and temporal interpolation by 0.45--1.38\,dB on 202 Waymo validation scenes with eight front-camera inputs. The DGGT integration also improves interpolation by 4.41\,dB on nuScenes without target-domain fitting. To isolate placement, we freeze the trained candidates and match the active count. On the first window of each Waymo scene, FORA gains 1.50\,dB over uniform allocation in reconstruction and 0.16\,dB in interpolation. Ranking by preview error alone recovers most of these gains. Temporal support shifts capacity toward weakly observed edges, sometimes at the expense of detail elsewhere.
\par\normalfont

\section{Introduction}
Consider the car in the first row of Fig.~\ref{fig:teaser}. A feed-forward model predicts its approximate shape, yet the wheel and lower body blend into the road. The adapted model restores the outline. Even with the same heads and the same total count, changing which pixels receive the extra primitives sharpens the wheel. The third row tells a different story. Both allocation rules recover the white body of the passing car. How much of the improvement comes from the new candidates, and how much from choosing where to use them?

Pixel-aligned predictors~\cite{pixelsplat,mvsplat,volsplat} create primitives wherever a camera samples a surface. In a moving video, sample density reflects the camera path as much as scene complexity. Repeated views of a smooth road accumulate capacity. A newly exposed boundary has few opportunities to contribute primitives. Feed-forward systems~\cite{gslrm,anysplat} generally lack the iterative densification stage of scene optimization~\cite{kerbl,absgs}.

Recent methods predict a spatial density~\cite{f4splat} or route features to experts with different output counts~\cite{splatweaver}. Dynamic scenes introduce a second source of variation~\cite{dusting,ondemand}. A facade and a moving silhouette may have equally strong gradients, yet only the facade may have consistent depth support in adjacent frames. The error left by an initial rendering provides a way to test which details the current representation misses.

FORA treats each extra Gaussian as a decision shared across space and time. A preview of the source images measures the error at each location. Reprojection estimates the number of reliable observations, taking motion and predicted lifetime into account. We protect one primitive at each retained location and rank the remaining increments across the video window. A diminishing sequence of marginal utilities~\cite{greedy} makes the selection exact for a fixed, separable objective. The renderer itself remains nonlinear.

We evaluate this design at two levels. First, we integrate FORA into four driving models on Waymo~\cite{waymo} and transfer two to nuScenes~\cite{nuscenes}. Second, we freeze trained predictions and vary only the assignments. Comparing uniform, shuffled, residual-based and support-aware rules separates the effect of the selection policy from the gains of the integrated model. We measure how much each source contributes to the final image after occlusion.

\section{Related Work}
\para{From radiance fields to feed-forward Gaussians}
NeRF~\cite{nerf} optimizes a continuous radiance field for each scene. Conditioning on image features~\cite{pixelnerf}, blending observations across views~\cite{ibrnet}, and building stereo cost volumes~\cite{mvsnerf} made it possible to transfer reconstruction across scenes. Gaussian splatting~\cite{kerbl} gives each primitive an explicit footprint. This makes the number and placement of primitives design choices. PixelSplat~\cite{pixelsplat} and MVSplat~\cite{mvsplat} lift image evidence to Gaussians. GS-LRM~\cite{gslrm} scales direct prediction, DepthSplat~\cite{depthsplat} couples prediction to depth estimation, and HiSplat~\cite{hi} distributes detail across scales.

\para{Geometry and observation density}
Point maps~\cite{dust3r} and joint camera and geometry prediction~\cite{vggt,flare} provide correspondences when calibration is unavailable. NoPoSplat~\cite{nopo} predicts Gaussians in a reference camera frame, and AnySplat~\cite{anysplat} accepts unconstrained views. Even with accurate cameras, a pixel-aligned predictor can produce many copies of the same surface. Long-LRM~\cite{longlrm} prunes predictions for long sequences. VolSplat~\cite{volsplat} and EVolSplat~\cite{evol} organize predictions in 3D to reduce dependence on the input sampling pattern. FORA keeps the host's pixel grid and uses the other frames to measure redundancy on that grid.

\para{Controlling density during scene optimization}
Mip-Splatting~\cite{mip} relates primitive scale to sampling frequency. Scaffold-GS~\cite{scaffold} derives view-dependent primitives from anchors. GaussianPro~\cite{gausspro} propagates geometry, AbsGS~\cite{absgs} changes the gradient criterion for splitting, and ResGS~\cite{resgs} adds smaller residual primitives. A large error can also come from transient content, which can mislead densification~\cite{robust}. MCMC-based splatting~\cite{mcmc} relocates primitives, while Taming 3DGS~\cite{taming} grows a scene toward a prescribed count. These methods establish that budget control and redistribution are useful even when a scene can be optimized repeatedly.

\para{Allocating primitives in a forward pass}
C3G~\cite{c3g} and TokenGS~\cite{token} use learned tokens to decouple primitive generation from image resolution. Off The Grid~\cite{offgrid} detects subpixel locations and uses patch entropy to vary density. EcoSplat~\cite{eco} learns to rank and adjust primitives for a requested count. F4Splat~\cite{f4splat} predicts where to densify and supports changing the budget at inference. Drawing on conditional routing~\cite{moe}, SplatWeaver~\cite{splatweaver} uses frequency cues to guide experts that emit different numbers of primitives. In a video, two equally detailed patches can differ in how often they are observed. FORA uses this difference to decide which patch receives the next slot, even when the patches occur at different times.

\para{Dynamic representations and allocation}
Deformable neural fields~\cite{dnerf,nerfies} map observations through a canonical space. Dynamic Gaussian models instead track persistent primitives~\cite{dynamic3d}, deform Gaussians over time~\cite{fourgs}, or model a joint space-time volume~\cite{native4d}. FreeTimeGS~\cite{free} allows primitives to appear at arbitrary times. Dusting the Phantom~\cite{dusting} redistributes capacity to recover fading content during optimization. On-Demand 4DGS~\cite{ondemand} samples spatiotemporal queries and decodes trajectories. Our decision variable is the number of active candidates at each source observation. The host retains control of their temporal rendering.

\para{Driving scenes}
Street Gaussians~\cite{street} and DrivingGaussian~\cite{drivinggaussian} model moving objects separately from the background. Later work reduces reliance on object trackers~\cite{trackless} and exploits temporal deformation and semantic context~\cite{coda}. Feed-forward systems span motion prediction~\cite{storm,nopo4}, causal attention~\cite{forward}, reconstruction from unposed images~\cite{dggt,recon}, and volumetric fusion~\cite{unisplat,evol4}. ADGaussian~\cite{adgaussian} integrates depth with RGB, while Drive2Gauss~\cite{drive2} reconstructs from generated color, depth, and flow. These input differences motivate paired comparisons within each host.
\begin{figure*}[t]
\centering\includegraphics[width=\linewidth]{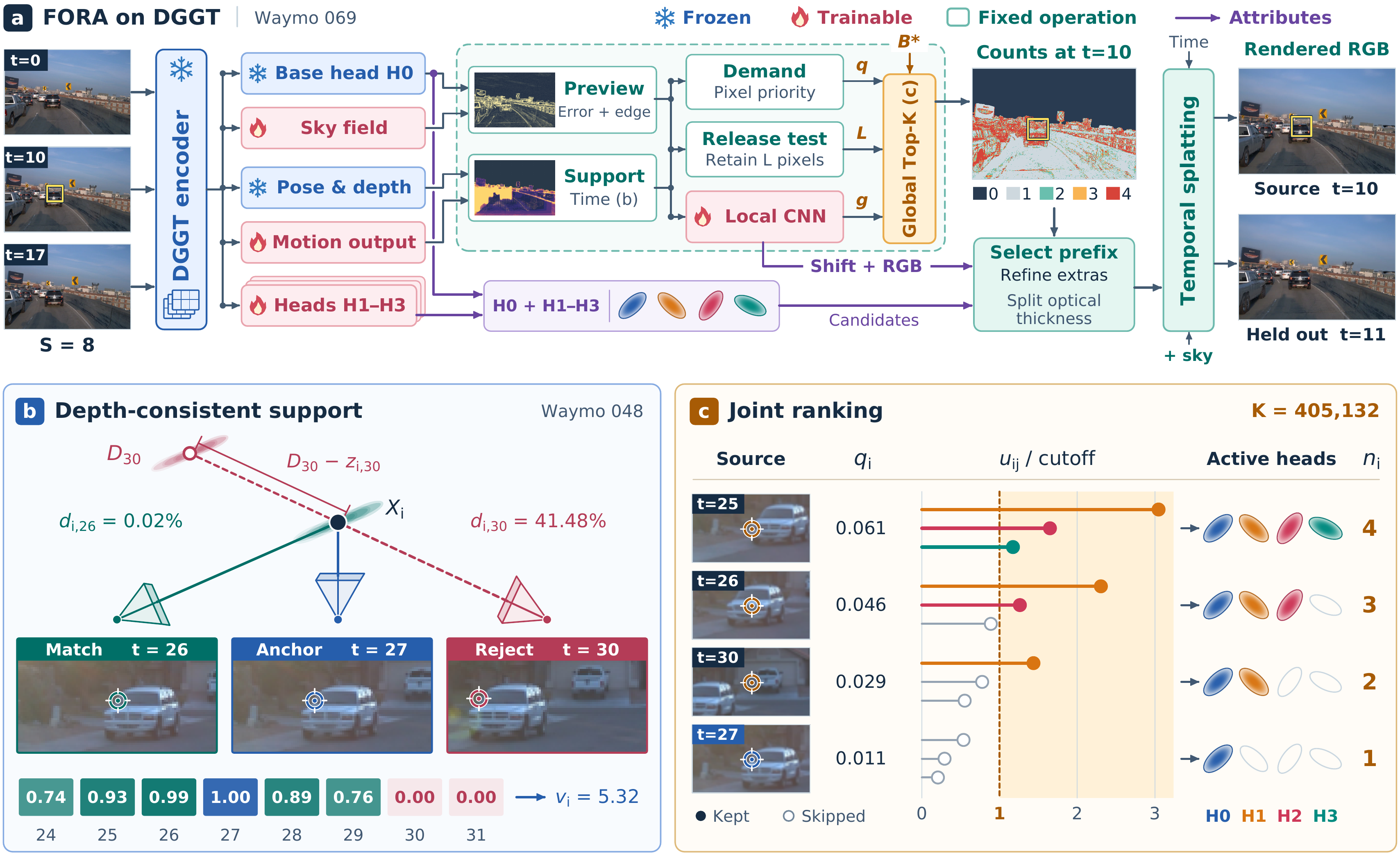}
\caption{\textbf{FORA on DGGT.} (a) Source views determine the active candidates. (b) The windshield point at $t=27$ passes the depth test at $t=26$ and fails the 5\% test at $t=30$. The rays are schematic. Eight weights sum to $v_i=5.32$ before rounding. (c) Four pixels in the same Waymo 048 window share the $K$th largest utility as their cutoff. Filled markers add one Gaussian each. The anchor in (b) keeps only its base.}
\label{fig:arch}
\end{figure*}

\section{Method}
\subsection{From a video to a constrained allocation}
Given $S$ front-camera images $I_s\in[0,1]^{H\times W\times3}$, we seek a Gaussian representation that reconstructs the source images and supports rendering at intermediate times. We index a source pixel by $i=(s,u)$ and let $M=SHW$. The host provides camera geometry, depth $D_s$, and features for Gaussian prediction. The DGGT~\cite{dggt} implementation in Fig.~\ref{fig:arch} predicts a base candidate and three additional candidates per pixel. We use this implementation to specify the algorithm. Other hosts provide different geometry and rendering interfaces.

Let $\mathcal K$ be the retained set of foreground locations and $L=|\mathcal K|$. We assign $n_i=0$ outside $\mathcal K$ and $n_i\in\{1,2,3,4\}$ inside. For a requested count $B\geq L$, the active count is
\begin{equation}
 \sum_i n_i=B^\star,\qquad B^\star=\min(B,4L).
 \label{eq:budget}
\end{equation}
The default $B=M$ gives $1{,}450{,}400$ available foreground slots at $S=8$, $H=350$, $W=518$. A separate sky representation handles the background. A sky pixel can therefore contribute capacity without requiring a foreground primitive. A request below $L$ violates the protected minimum. A request above $4L$ saturates the candidate bank.

\subsection{Source evidence and temporal support}
\para{Source rendering error}
We render the first candidate at every valid location, together with the sky, to obtain a source preview $\widehat I^0$. Let $e_i=\|I_i-\widehat I_i^0\|_1/3$ be its mean absolute color error. For intensity $\bar I$ averaged over channels, we compute an edge response $a_i$ by taking the maximum of $|\partial_x\bar I|+|\partial_y\bar I|$ over a $3\times3$ neighborhood and clipping at one. The residual measures what the base representation still misses. Edge strength alone cannot distinguish a well-rendered boundary from a missing one.

\para{Support from other frames}
We unproject pixel $i$ to $X_i$ and project it into source camera $t\ne s$. Denote its rounded image coordinate by $u_{it}$ and its camera-space depth by $z_{it}$. The relative depth disagreement is
\begin{equation}
 d_{it}=\frac{|D_t(u_{it})-z_{it}|}{\max(D_t(u_{it}),10^{-5})}.
\end{equation}
The indicator $m_{it}$ requires positive projected depth, a valid in-frame foreground correspondence, and $d_{it}<0.05$. Let $p_i$ be the dynamic probability, $\gamma_i$ the base lifetime, and $\Delta t$ the difference in host time coordinates. For DGGT these coordinates span $[0,S/4]$ within the window. With $[x]_+=\max(0,x)$, we define
\begin{align}
 \ell_i(\Delta t)&=10^{-\Delta t^2/(\gamma_i^2+10^{-6})},\\
 v_i&=1+\sum_{t\ne s}m_{it}(1-p_i)(1-p_{t,u_{it}})\notag\\
 &\hspace{25mm}\cdot\ell_i(\Delta t)[1-20d_{it}]_+ .
 \label{eq:support}
\end{align}
The initial unit is the observation itself. Thus $1\leq v_i\leq S$. A point with many geometrically consistent but short-lived observations can have a small effective support. The factor suppressing dynamic correspondences is conservative because rigid reprojection is unreliable for moving objects.

\begin{figure*}[t]
\centering\includegraphics[width=\linewidth]{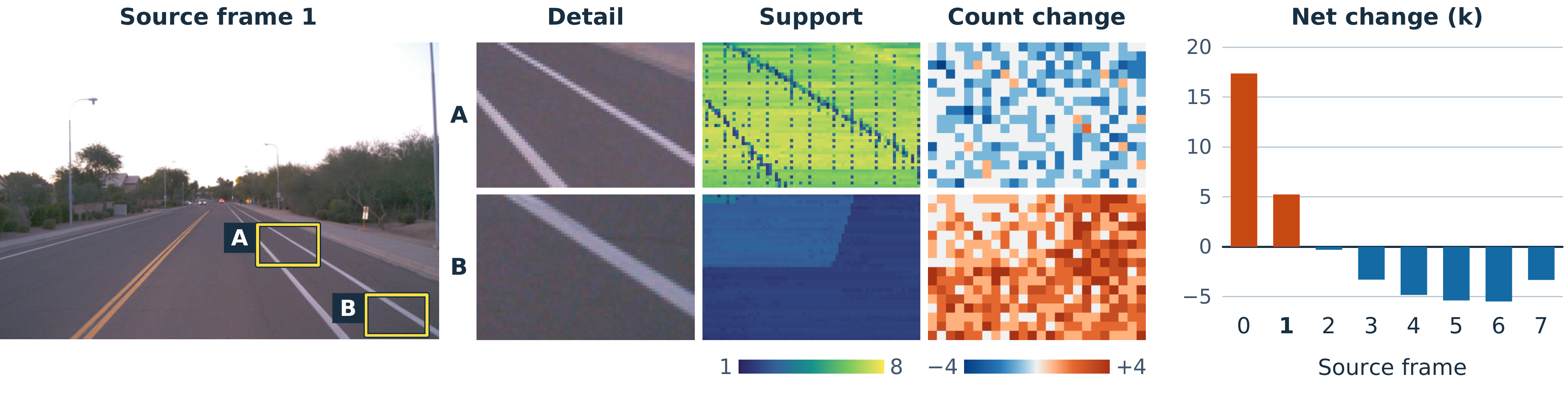}
\caption{\textbf{Temporal support at a fixed budget.} Switching on $1+1/v_i$ with the learned correction fixed removes 249 Gaussians from A (mean support 6.37) and adds 652 to B (2.14). Both crops are $72\times48$ pixels in Waymo 010. Cells show changes per $3\times3$ block, clipped at $\pm4$. Bars show net changes in thousands and sum to zero.}
\label{fig:switch}
\end{figure*}
\para{Demand for additional primitives}
We combine these signals into a scalar demand
\begin{equation}
 q_i=e_i(1+v_i^{-1})(1+0.35a_i+0.25p_i).
 \label{eq:score}
\end{equation}
At $S=8$, two otherwise equal pixels with support one and eight receive multipliers of $2$ and $1.125$. The poorly supported observation has $1.78$ times the priority. A small residual still limits its demand. Figure~\ref{fig:switch} shows the effect along a lane marking. The two crops compete with the entire window, so their changes need not cancel.

\subsection{Testing redundancy before release}
The base candidate protects surfaces for which no substitute is available. We consider releasing a base slot only when the window has few background pixels. We number source frames from zero and protect all even-indexed frames. Only odd-indexed observations can relinquish slots. This asymmetry prevents two observations from simultaneously relying on each other for coverage.

A potential donor and its protected counterpart must both have $p<0.1$, $e<0.018$, and $a<0.045$. We further require $d_{it}<0.012$, $|\Delta t|<0.65$, and a counterpart lifetime exceeding $2|\Delta t|$. Given $M_{\rm sky}$ excluded pixels, the maximum number of tentative releases is
\begin{equation}
 \min\!\left(\lfloor0.025M\rfloor,
        [\lfloor0.12M\rfloor-M_{\rm sky}]_+\right).
\end{equation}
Among eligible observations we take the smallest residuals first. We temporarily remove the selected set and render the source views again. Let $\delta_i$ be the change in absolute color error. We veto the entire proposal when the mean change exceeds $5\times10^{-5}$. Otherwise a location is released only if the maximum change in its $3\times3$ neighborhood is at most $0.005$. This empirical test protects the observed views. It cannot guarantee that a later disocclusion will remain intact.

\subsection{Selecting extra primitives across the window}
Each retained pixel contributes up to three incremental proposals. For $j\in\{1,2,3\}$, the $j$th proposal takes a location from $j$ to $j+1$ primitives. We begin with the incremental gain of a logarithmic count utility and a bounded learned modulation
\begin{equation}
 b_{ij}=\max(q_i,10^{-6})\log\!\frac{j+1}{j}
            \left(1+0.4\tanh g_{ij}\right).
\end{equation}
A local network predicts $g_{ij}$ from source features. The explicit-rule variant sets $g_{ij}=0$. Since the correction could invert neighboring increments, the evaluated checkpoint enforces a decreasing sequence via
\begin{equation}
 u_{ij}=\big(1-0.001(j-1)\big)\min_{1\leq k\leq j}b_{ik}.
 \label{eq:utility}
\end{equation}
Given the retained set, we solve
\begin{equation}
 \max_{\{n_i\}}\ \sum_{i\in\mathcal K}\sum_{j=1}^{n_i-1}u_{ij}
 \quad\text{subject to Eq.~\eqref{eq:budget} and }1\leq n_i\leq4 .
 \label{eq:opt}
\end{equation}

\para{Optimality for fixed utilities}
With fixed utilities, Eq.~\eqref{eq:opt} is a separable discrete resource allocation problem~\cite{greedy}. Select the $K=B^\star-L$ largest increments among the $3L$ proposals. Since each sequence is decreasing, selecting an increment implies selection of every preceding increment at that pixel. Hence the selection is feasible. Every feasible assignment selects exactly $K$ increments, whose sum is bounded by the sum of the $K$ largest. The proposed selection attains this bound. This argument applies to the separable surrogate for a fixed $\mathcal K$. Occlusion and compositing couple actual rendering errors across pixels, so it gives no global optimality guarantee for PSNR.

\para{Cost}
Projecting $M$ observations into the other cameras requires $O(SM)$ work. We process one destination camera at a time, using $O(M)$ auxiliary storage for support accumulation. Ranking operates on three increments per retained pixel. Candidate prediction precedes selection. Storage also depends on the attributes carried by each primitive, as explored in MEGA~\cite{mega}. Active count alone therefore measures neither peak memory nor inference time.

\begin{figure*}[t]
\centering\includegraphics[width=\linewidth]{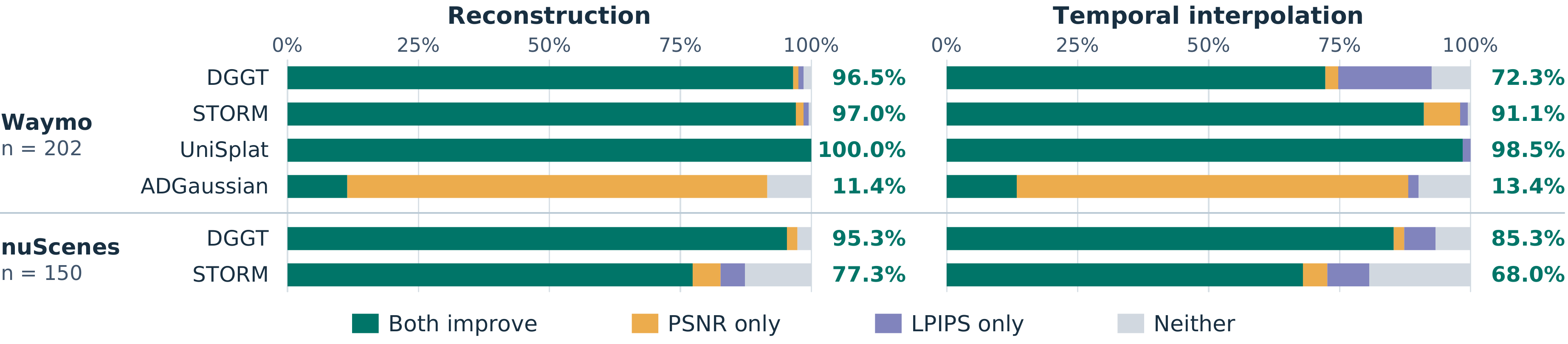}
\caption{\textbf{How often do PSNR and LPIPS improve together?} For each scene at $S=8$, we compare the mean frame scores of each host with and without FORA. The percentages give the share of scenes with both higher PSNR and lower LPIPS. Ties do not count as gains.}
\label{fig:jointmetrics}
\end{figure*}
\subsection{What an additional Gaussian represents}
We initialize three heads from the original Gaussian head. Each predicts a bounded displacement and color residual. In the source camera, a lateral displacement is scaled by the pixel footprint $z_i/f_x$ or $z_i/f_y$, with an upper bound of $0.8$ pixels per axis. We bound depth changes by $2.5\%$ and color changes by $0.1$ per channel. The base retains its position and color.

Increasing the count also changes opacity. For a candidate with raw opacity $\alpha_{ij}$, we divide its optical thickness by the number of active candidates at its source location,
\begin{equation}
 \tau_{ij}=-\frac{\log(1-\alpha_{ij})}{n_i},\qquad
 \alpha'_{ij}(t)=1-\exp[-\tau_{ij}\rho_{ij}(t)] .
\end{equation}
We clamp raw opacity below one. The temporal weight $\rho$ mixes lifetime decay and the source's interpolation weight according to its dynamic probability. For identical coincident candidates with unit temporal weight, multiplying their transmittances yields $1-\alpha$. This identity explains why copying a head need not darken a surface. It does not hold for independently displaced candidates with differing opacities.

\subsection{Learning the candidate attributes and ranking correction}
The DGGT encoder, pose estimator, depth predictor, and first Gaussian head remain frozen. We train the three extra heads, the local refinement and gain predictors, the sky color and scale network, and the final dynamic classifier layer. The local predictor uses the input RGB, signed residual, log depth, edge response, dynamic probability, normalized support, and base opacity and color. Two $3\times3$ convolutions produce 32-channel features. The gain head receives detached features and is supervised separately from the discrete selection.

Every 12 updates, we cycle over an extra tier $j$. At locations with $n_i=j+1$ we remove the last active tier, render again, and measure the resulting increase in error. Let $E$ and $E^{-j}$ be full and reduced absolute error maps and $A_5$ a $5\times5$ average. The auxiliary target is
\begin{equation}
 y_{ij}=\operatorname{clip}_{[-1,1]}\!
 \left(\frac{3 A_5(E^{-j}-E)_i}{A_5(E)_i+0.01}\right).
\end{equation}
We regress $\tanh g_{ij}$ to this detached target with a smooth $L_1$ loss on the selected locations. Removing a tier at many locations gives a local proxy for its value. It does not isolate the counterfactual contribution of a single Gaussian.

The reconstruction objective combines color $L_1$, structural dissimilarity, MSE, foreground coverage, dynamic classification, perceptual, sky-interior, and edge-weighted losses with weights $1,0.08,0.5,0.25,0.02,0.05,0.1,0.1$, respectively. We weight the gain loss by $0.02$ and the squared offset penalty by $0.0005$. The LPIPS~\cite{lpips} weight ramps up over ten epochs. All of these targets are computed on training scenes.
\section{Experiments}
\setlength{\dblfloatsep}{9pt plus 1pt minus 1pt}\setlength{\dbltextfloatsep}{10pt plus 1pt minus 1pt}
\label{sec:experiments}

\begin{table*}[t]
\caption{\textbf{Full-sequence reconstruction and temporal interpolation.} Bold marks the better score for each baseline and its FORA variant at the same $S$ on the same dataset. PSNR is in dB, LPIPS uses AlexNet, and aligned D-RMSE is in meters. All adapters were trained on Waymo at $S=8$.}
\label{tab:main}
\centering\small\setlength{\tabcolsep}{3.2pt}\renewcommand{\arraystretch}{1.0}
\begin{tabular*}{\textwidth}{@{\extracolsep{\fill}}lccccccccc@{}}
\toprule
&&\multicolumn{4}{c}{\textbf{Reconstruction}}&\multicolumn{4}{c}{\textbf{Temporal interpolation}}\\
\cmidrule(lr){3-6}\cmidrule(lr){7-10}
Method & $S$ &PSNR\ud&SSIM\ud&LPIPS\dd&D-RMSE\dd&PSNR\ud&SSIM\ud&LPIPS\dd&D-RMSE\dd\\
\midrule

\multicolumn{10}{@{}l}{\color{accent}\textbf{Waymo validation \enspace$\cdot$\enspace 202 scenes}} \\
\cmidrule{1-10}
 & 4 & 28.24 & 0.8713 & 0.0998 & 3.904 & 25.86 & 0.8077 & 0.1346 & \textbf{3.969} \\
DGGT & 8 & 28.81 & 0.8832 & 0.0880 & 3.839 & 26.74 & 0.8342 & 0.1149 & \textbf{3.934} \\
 & 16 & 28.44 & 0.8760 & 0.0938 & 3.839 & 26.40 & 0.8291 & 0.1202 & \textbf{3.980} \\
\noalign{\vskip 1.6pt\begingroup\color{black!22}\hrule height .24pt\endgroup\vskip 1.6pt}
 & 4 & \textbf{32.17} & \textbf{0.9060} & \textbf{0.0662} & \textbf{3.895} & \textbf{27.25} & \textbf{0.8175} & \textbf{0.1148} & 4.023 \\
DGGT\,\textcolor{accent}{+\,FORA} & 8 & \textbf{32.38} & \textbf{0.9077} & \textbf{0.0622} & \textbf{3.820} & \textbf{28.12} & \textbf{0.8406} & \textbf{0.1008} & 3.974 \\
 & 16 & \textbf{31.84} & \textbf{0.8998} & \textbf{0.0677} & \textbf{3.809} & \textbf{27.80} & \textbf{0.8349} & \textbf{0.1064} & 4.003 \\
\noalign{\vskip 2.3pt\begingroup\color{black!42}\hrule height .38pt\endgroup\vskip 2.3pt}
 & 4 & 27.33 & 0.8660 & 0.0744 & 6.123 & 26.88 & 0.8468 & \textbf{0.0796} & 5.997 \\
STORM & 8 & 25.28 & 0.8231 & 0.1211 & 5.976 & 25.82 & 0.8234 & 0.1080 & 5.659 \\
 & 16 & 23.62 & 0.7783 & 0.1794 & 5.684 & 23.64 & 0.7590 & 0.1760 & 5.576 \\
\noalign{\vskip 1.6pt\begingroup\color{black!22}\hrule height .24pt\endgroup\vskip 1.6pt}
 & 4 & \textbf{28.47} & \textbf{0.8750} & \textbf{0.0704} & \textbf{6.109} & \textbf{27.61} & \textbf{0.8522} & 0.0801 & \textbf{5.983} \\
STORM\,\textcolor{accent}{+\,FORA} & 8 & \textbf{27.33} & \textbf{0.8450} & \textbf{0.0919} & \textbf{5.953} & \textbf{27.07} & \textbf{0.8365} & \textbf{0.0932} & \textbf{5.638} \\
 & 16 & \textbf{26.37} & \textbf{0.8155} & \textbf{0.1224} & \textbf{5.653} & \textbf{25.41} & \textbf{0.7867} & \textbf{0.1374} & \textbf{5.545} \\
\noalign{\vskip 2.3pt\begingroup\color{black!42}\hrule height .38pt\endgroup\vskip 2.3pt}
 & 4 & 28.68 & 0.9100 & 0.0639 & 4.945 & 26.61 & 0.8559 & 0.1133 & 5.057 \\
UniSplat & 8 & 28.68 & 0.9100 & 0.0639 & 4.941 & 26.61 & 0.8559 & 0.1133 & 5.055 \\
 & 16 & 28.69 & 0.9100 & 0.0639 & 4.940 & 26.62 & 0.8560 & 0.1133 & 5.055 \\
\noalign{\vskip 1.6pt\begingroup\color{black!22}\hrule height .24pt\endgroup\vskip 1.6pt}
 & 4 & \textbf{30.17} & \textbf{0.9218} & \textbf{0.0477} & \textbf{4.842} & \textbf{27.31} & \textbf{0.8635} & \textbf{0.0958} & \textbf{4.964} \\
UniSplat\,\textcolor{accent}{+\,FORA} & 8 & \textbf{30.18} & \textbf{0.9218} & \textbf{0.0476} & \textbf{4.838} & \textbf{27.32} & \textbf{0.8635} & \textbf{0.0957} & \textbf{4.960} \\
 & 16 & \textbf{30.18} & \textbf{0.9218} & \textbf{0.0475} & \textbf{4.836} & \textbf{27.32} & \textbf{0.8636} & \textbf{0.0956} & \textbf{4.959} \\
\noalign{\vskip 2.3pt\begingroup\color{black!42}\hrule height .38pt\endgroup\vskip 2.3pt}
 & 4 & 26.60 & 0.7476 & \textbf{0.1183} & \textbf{5.762} & 22.85 & 0.7105 & \textbf{0.1826} & \textbf{6.143} \\
ADGaussian & 8 & 26.60 & 0.7476 & \textbf{0.1183} & \textbf{5.762} & 22.85 & 0.7105 & \textbf{0.1826} & \textbf{6.143} \\
 & 16 & 26.60 & 0.7476 & \textbf{0.1183} & \textbf{5.762} & 22.85 & 0.7105 & \textbf{0.1826} & \textbf{6.144} \\
\noalign{\vskip 1.6pt\begingroup\color{black!22}\hrule height .24pt\endgroup\vskip 1.6pt}
 & 4 & \textbf{27.39} & \textbf{0.7530} & 0.1326 & 6.158 & \textbf{23.30} & \textbf{0.7166} & 0.1928 & 6.454 \\
ADGaussian\,\textcolor{accent}{+\,FORA} & 8 & \textbf{27.40} & \textbf{0.7529} & 0.1328 & 6.160 & \textbf{23.30} & \textbf{0.7165} & 0.1929 & 6.455 \\
 & 16 & \textbf{27.41} & \textbf{0.7528} & 0.1332 & 6.163 & \textbf{23.30} & \textbf{0.7165} & 0.1930 & 6.458 \\
\midrule
\multicolumn{10}{@{}l}{\color{accent}\textbf{nuScenes zero-shot transfer \enspace$\cdot$\enspace 150 scenes}} \\
\cmidrule{1-10}
 & 4 & 24.63 & 0.8661 & 0.1264 & 5.601 & 21.78 & 0.7499 & 0.1781 & \textbf{5.627} \\
DGGT & 8 & 24.85 & 0.8725 & 0.1169 & 5.561 & 22.29 & 0.7639 & 0.1591 & \textbf{5.637} \\
 & 16 & 24.37 & 0.8579 & 0.1277 & 5.592 & 21.98 & 0.7522 & 0.1693 & \textbf{5.727} \\
\noalign{\vskip 1.6pt\begingroup\color{black!22}\hrule height .24pt\endgroup\vskip 1.6pt}
 & 4 & \textbf{32.51} & \textbf{0.8974} & \textbf{0.0798} & \textbf{5.597} & \textbf{26.56} & \textbf{0.7700} & \textbf{0.1382} & 5.665 \\
DGGT\,\textcolor{accent}{+\,FORA} & 8 & \textbf{32.31} & \textbf{0.8954} & \textbf{0.0794} & \textbf{5.556} & \textbf{26.70} & \textbf{0.7756} & \textbf{0.1327} & 5.666 \\
 & 16 & \textbf{31.24} & \textbf{0.8798} & \textbf{0.0915} & \textbf{5.587} & \textbf{26.15} & \textbf{0.7625} & \textbf{0.1451} & 5.750 \\
\noalign{\vskip 2.3pt\begingroup\color{black!42}\hrule height .38pt\endgroup\vskip 2.3pt}
 & 4 & 26.05 & \textbf{0.8334} & \textbf{0.0969} & 8.851 & 24.94 & \textbf{0.7793} & \textbf{0.1127} & 8.510 \\
STORM & 8 & 24.70 & 0.7918 & 0.1275 & 8.548 & 24.35 & \textbf{0.7556} & \textbf{0.1337} & 8.057 \\
 & 16 & 23.42 & 0.7479 & 0.1761 & 8.168 & 22.96 & 0.7009 & 0.1868 & 7.949 \\
\noalign{\vskip 1.6pt\begingroup\color{black!22}\hrule height .24pt\endgroup\vskip 1.6pt}
 & 4 & \textbf{26.18} & 0.8319 & 0.0986 & \textbf{8.842} & \textbf{25.00} & 0.7758 & 0.1161 & \textbf{8.501} \\
STORM\,\textcolor{accent}{+\,FORA} & 8 & \textbf{25.22} & \textbf{0.7949} & \textbf{0.1207} & \textbf{8.538} & \textbf{24.45} & 0.7530 & 0.1338 & \textbf{8.053} \\
 & 16 & \textbf{24.29} & \textbf{0.7567} & \textbf{0.1550} & \textbf{8.160} & \textbf{23.15} & \textbf{0.7029} & \textbf{0.1781} & \textbf{7.946} \\

\bottomrule
\end{tabular*}
\end{table*}
\subsection{Evaluation protocol}
\para{Training and development}
We train the integrations on 798 Waymo training scenes~\cite{waymo} at $S=8$, sampling one window per scene per epoch. The DGGT integration uses epoch 200 (159,600 updates). The other three use epoch 150 (119,700 updates). DGGT uses AdamW~\cite{adamw} with weight decay $10^{-4}$, a 1,000-step warm-up and cosine decay. Peak learning rates are $2\times10^{-5}$ for the new heads, $10^{-4}$ for local and sky parameters, $2\times10^{-4}$ for the gain head, and $2\times10^{-6}$ for the dynamic classifier. We use the final scheduled checkpoints. Waymo validation was monitored during development. We report validation results and do not treat these scenes as a blind test set.

\para{One front camera, four host interfaces}
DGGT~\cite{dggt} uses its released Waymo single-view checkpoint at $518\times350$ and predicts cameras from the sources. We interpolate predicted rotations and translations without target-view pose refinement. \mbox{STORM}~\cite{storm} uses a community reproduction at $240\times160$ with source calibration and motion-aware rendering. UniSplat~\cite{unisplat} uses calibrated inputs at $518\times350$. ADGaussian~\cite{adgaussian} uses source depth and cameras at $480\times320$. The \mbox{STORM} and ADGaussian integrations additionally use source sky masks. UniSplat and ADGaussian render from the two temporal neighbors and blend at the query time. ADGaussian also retains its source reconstruction check. The baseline and integrated pipelines thus differ in more than the allocation decision. We use frozen interventions to test that decision separately.

\para{Full-sequence scoring}
We evaluate all 202 Waymo validation scenes. Consecutive $S$-frame windows reconstruct 39,987 unique front-camera frames. The last window borrows context without rescoring earlier frames. For interpolation, even frames predict the intervening odd frames and vice versa in independent passes. No features carry over between windows. Each interior target is withheld from its own pass and scored once, yielding 39,583 targets.

\begin{figure*}[t]
\centering\includegraphics[width=.985\linewidth]{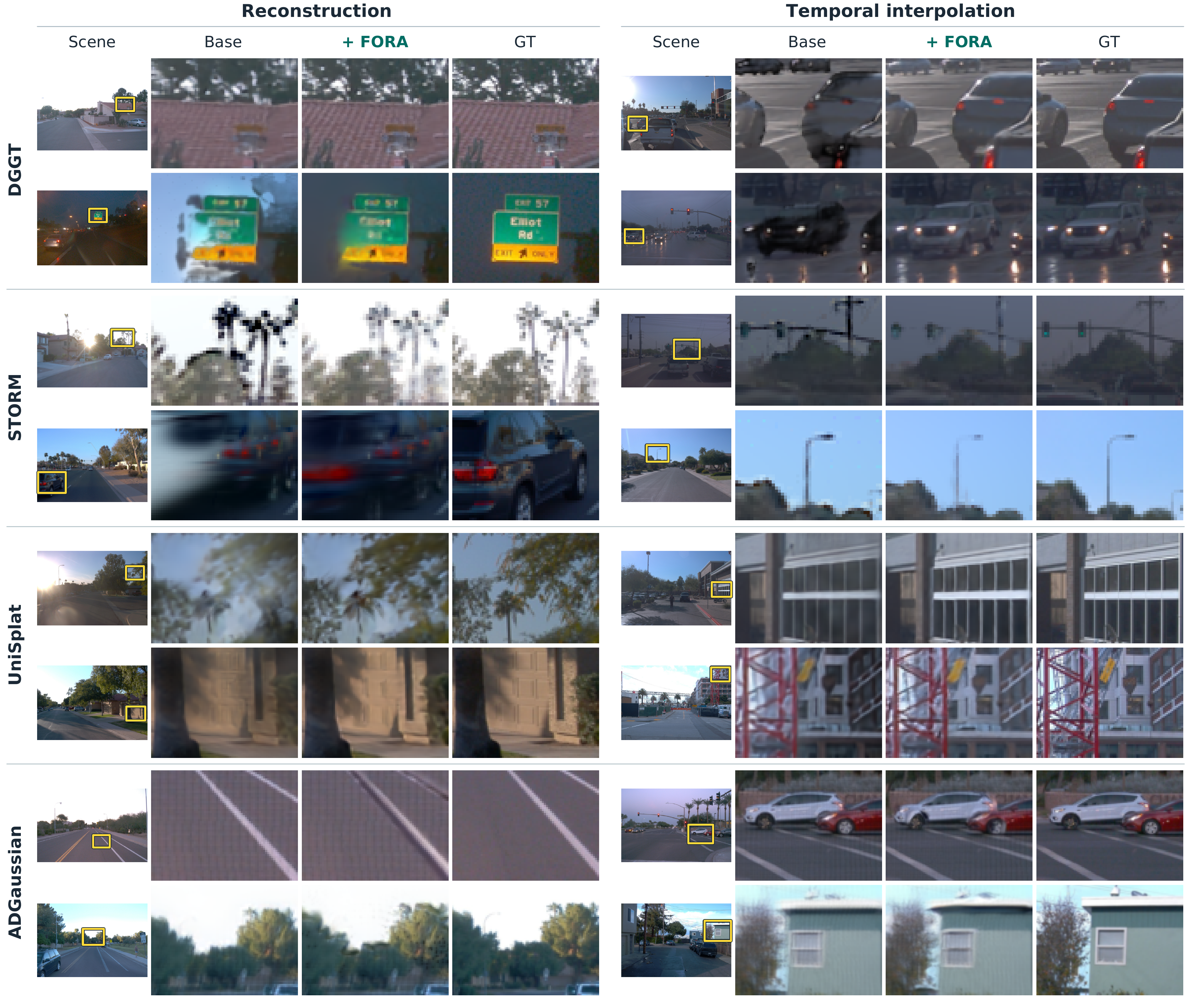}
\caption{\textbf{Waymo at $S=8$.} Each host has two reconstructions and two held-out interpolations. Yellow boxes locate the enlarged crops of the baseline, FORA and ground truth. We select examples by host and compare fixed regions in Fig.~\ref{fig:common}.}
\label{fig:comparison}
\end{figure*}

\para{Zero-shot transfer}
We use \texttt{CAM\_FRONT} in all 150 nuScenes validation scenes~\cite{nuscenes}. We insert four times between adjacent 2\,Hz keyframes and match the nearest real images. Removing 490 repeated tokens leaves 29,005 images at roughly 10\,Hz. We query the index midpoint for 28,705 interior targets and reuse the Waymo SegFormer-B0~\cite{segformer} sky predictor. Zero-shot means no nuScenes fitting, model selection, or pose refinement. We cannot exclude prior exposure in third-party pretraining.

\para{Metrics}
We average image-wise PSNR, SSIM with a $7\times7$ window~\cite{ssim}, and LPIPS-Alex~\cite{lpips}. For D-RMSE we fit scale and shift on valid non-sky LiDAR samples per image before computing depth error. We compute paired differences on identical images. We estimate 95\% confidence intervals by paired scene bootstrap~\cite{bootstrap}. For full sequences we draw 5,000 resamples, preserving each sampled scene's frame count. Medians and wins weight scenes equally.

\subsection{Results on Waymo}
\para{Reconstruction gains span four host models}
At $S=8$, the largest Waymo reconstruction gain in Table~\ref{tab:main} comes from DGGT, from 28.81 to 32.38\,dB. Perceptual distance falls from 0.088 to 0.062. The gain is positive in 197 of 202 scenes. UniSplat improves in every scene despite a smaller mean change of 1.49\,dB. 

\begin{table*}[t]
\caption{\textbf{Consistency across scenes at $S=8$.} PSNR gains over each host in dB. The mean weights frames equally. The median and the fraction of scenes with a positive gain give each scene equal weight.}
\label{tab:paired}\centering\small
\setlength{\tabcolsep}{3.5pt}\renewcommand{\arraystretch}{1.13}
\begin{tabular*}{\linewidth}{@{\extracolsep{\fill}}llrrrrrr@{}}
\toprule
&&\multicolumn{3}{c}{Reconstruction}&\multicolumn{3}{c}{Temporal interpolation}\\
\cmidrule(lr){3-5}\cmidrule(lr){6-8}
Dataset&Host&Mean&Median&Wins&Mean&Median&Wins\\
\midrule
Waymo & DGGT & $+3.57$ & $+2.71$ & 197/202 & $+1.38$ & $+0.58$ & 151/202 \\
 & STORM & $+2.05$ & $+2.06$ & 199/202 & $+1.24$ & $+1.22$ & 198/202 \\
 & UniSplat & $+1.49$ & $+1.41$ & 202/202 & $+0.71$ & $+0.59$ & 199/202 \\
 & ADGaussian & $+0.80$ & $+0.79$ & 185/202 & $+0.45$ & $+0.29$ & 178/202 \\
\midrule
nuScenes & DGGT & $+7.46$ & $+4.99$ & 146/150 & $+4.41$ & $+1.84$ & 131/150 \\
 & STORM & $+0.52$ & $+0.69$ & 124/150 & $+0.10$ & $+0.33$ & 109/150 \\
\bottomrule
\end{tabular*}
\end{table*}

\begin{figure*}[t]
\centering\includegraphics[width=.965\linewidth]{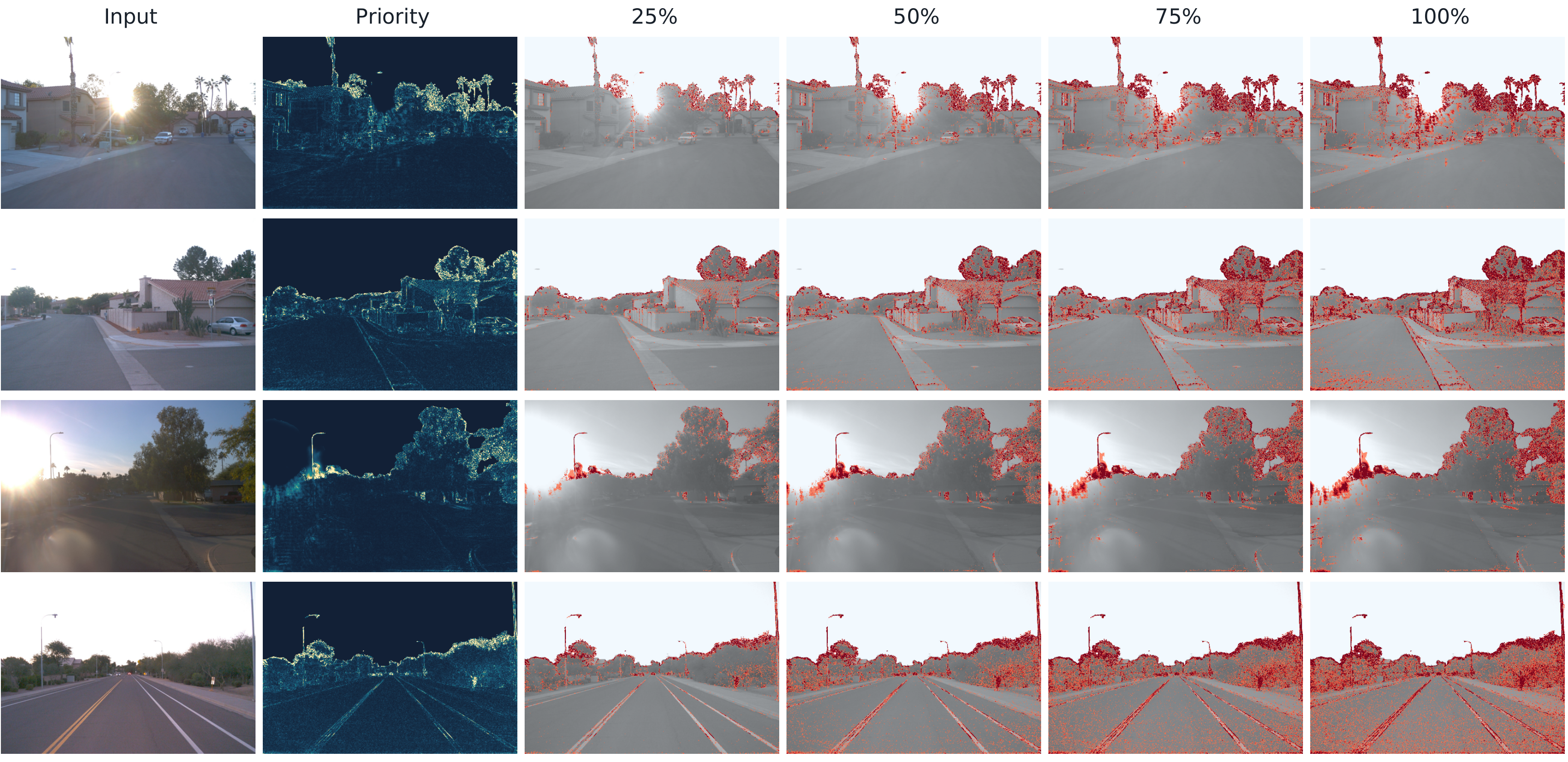}
\caption{\textbf{Budget sweep.} Priority $q_i$ increases from blue to yellow. Darker red denotes more extra Gaussians at the source pixel. Percentages refer to the entire window's optional capacity, with one candidate reserved at each retained location.}
\label{fig:pyramid}
\end{figure*}

\begin{figure*}[t]
\centering\includegraphics[width=\linewidth]{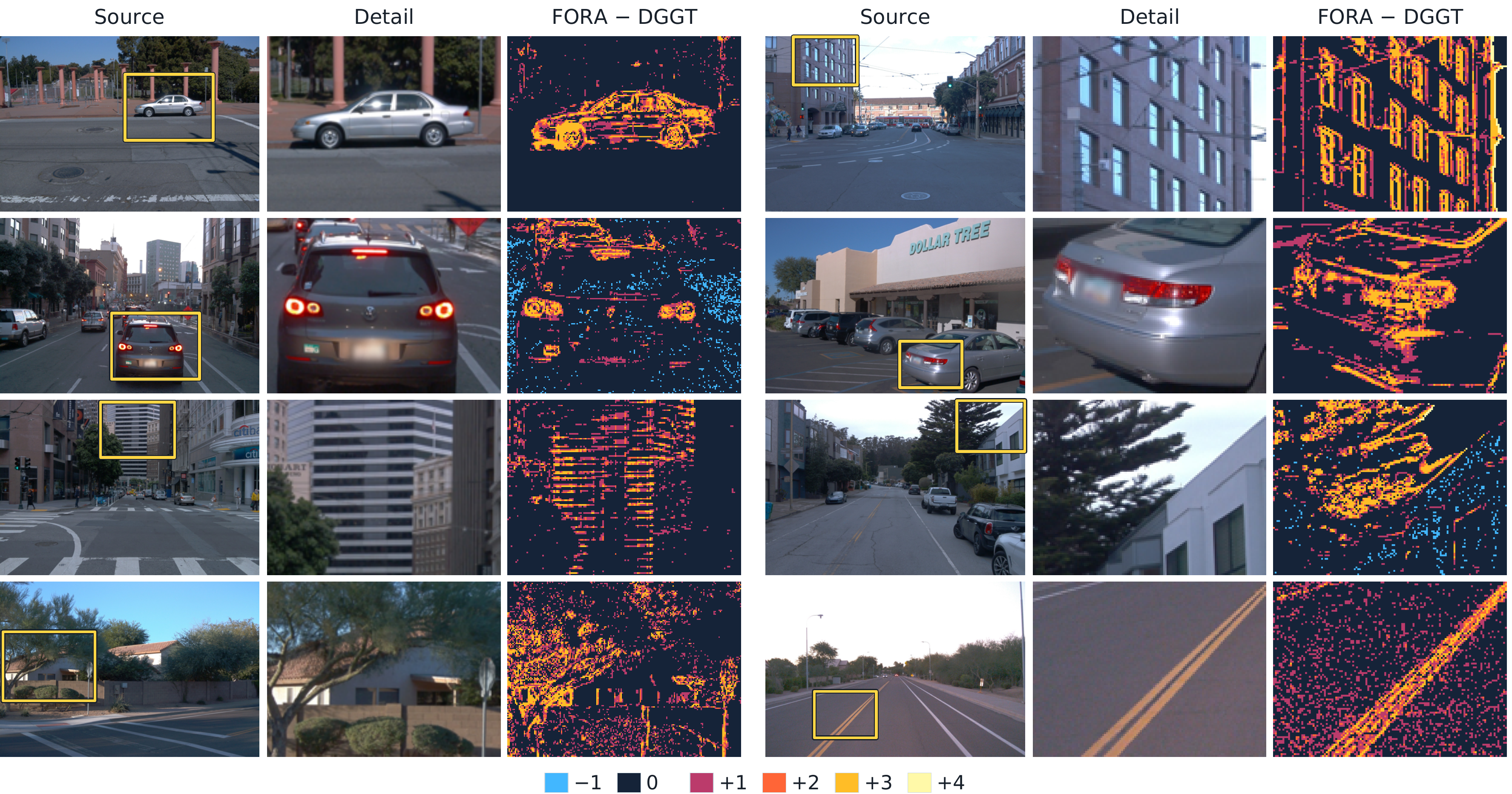}
\caption{\textbf{Changes in source density.} Each triplet pairs the boxed detail with its signed change in foreground Gaussians per pixel relative to DGGT. Warm colors mark additions, blue marks a removal and navy indicates no change. The first two scenes also appear in Fig.~\ref{fig:teaser}.}
\label{fig:distribution}
\end{figure*}

\para{Held-out images are a stricter test}
The allocator sees residuals only at source times. On withheld images, DGGT gains 1.38\,dB and \mbox{STORM} gains 1.24\,dB. The medians differ more sharply, at 0.58 and 1.22\,dB respectively. \mbox{STORM} improves in 198 of 202 scenes, compared with 151 for DGGT. Thus the mean alone understates the difference in consistency between these two integrations.

\para{Where the metrics disagree}
ADGaussian reconstruction PSNR increases by 0.80\,dB, while LPIPS worsens by 0.0145 and aligned depth error increases by 0.398\,m. Only 23 of the 185 scenes with higher reconstruction PSNR also improve in LPIPS (Fig.~\ref{fig:jointmetrics}). For UniSplat both metrics improve in all 202 scenes. DGGT also incurs a smaller 0.040\,m increase in interpolation depth error. In contrast, UniSplat improves all four metrics on both tasks. 

\para{Localizing the improvements}
Across 16 selected scenes (Fig.~\ref{fig:comparison}), FORA reduces halos around palms but leaves the passing car blurred on \mbox{STORM}. On matched crops, \mbox{STORM} gains more than UniSplat on the palms and less on the garage windows (Fig.~\ref{fig:common}).

\begin{figure*}[t]
\centering\includegraphics[width=\linewidth]{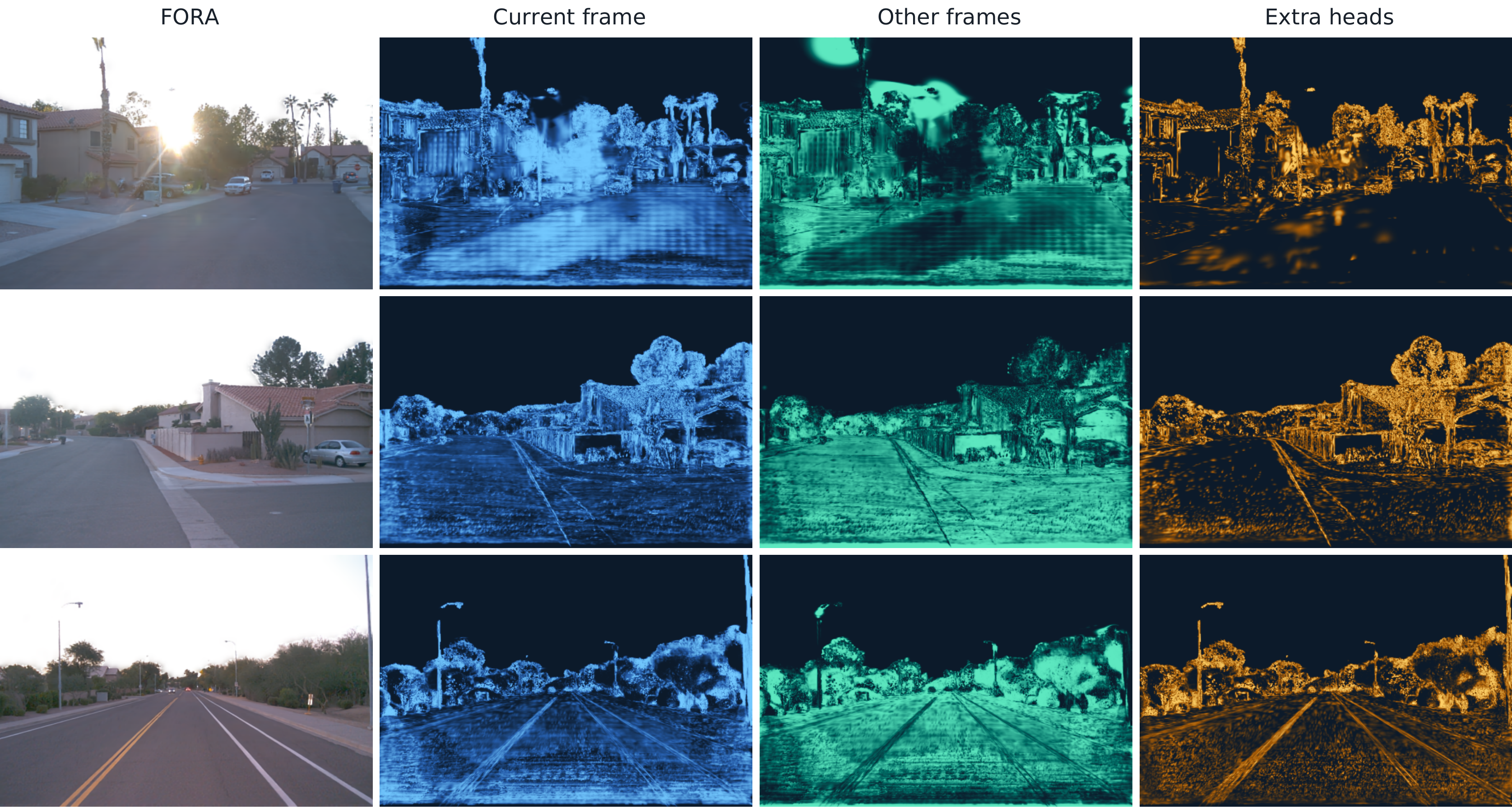}
\caption{\textbf{Foreground contribution by source.} Blue and green partition compositing weight between the current and other source frames. Gold shows all extra heads across all times. Brightness denotes compositing weight on a linear scale from zero to one, excluding sky.}
\label{fig:origin}
\end{figure*}

\subsection{Zero-shot evaluation on nuScenes}
The lower block of Table~\ref{tab:main} reports transfer with fixed weights and allocation thresholds. For DGGT at $S=8$, reconstruction improves from 24.85 to 32.31\,dB. Interpolation improves from 22.29 to 26.70\,dB, with a 95\% interval of $[3.60,5.27]$\,dB for the difference. The interpolation median is 1.84\,dB. The higher mean partly reflects a long positive tail, although the improvement extends to 131 of 150 scenes.

\mbox{STORM} transfers differently at $S=8$. Its reconstruction gain is 0.52\,dB, with an interval of $[0.21,0.80]$\,dB. Interpolation improves in 109 scenes, but the mean change is only 0.10\,dB and its interval spans $[-0.20,0.34]$\,dB (Table~\ref{tab:paired}). One scene loses 12.82\,dB. We keep it in the aggregate. The mean interpolation benefit for \mbox{STORM} remains unresolved. Figure~\ref{fig:zero} also shows a tenth-percentile DGGT interpolation ($-0.36$\,dB).

\subsection{Sensitivity to context length}
We freeze the weights and vary $S$ (Tables~\ref{tab:main} and~\ref{tab:paired}). On Waymo, DGGT gains 1.38--1.40\,dB on interpolation. \mbox{STORM} gains 0.73\,dB at $S=4$ and 1.77\,dB at $S=16$, yet its absolute score declines for both systems. FORA attenuates that decline.

DGGT transfers best in relative terms at $S=4$, but its nuScenes interpolation PSNR peaks at eight inputs. \mbox{STORM} gains only 0.14\,dB in four-input reconstruction while SSIM and LPIPS worsen. UniSplat and ADGaussian change little with $S$. $S$ affects both span and budget.

Even at fixed $S$, frames need not receive equal counts. In the eight-frame window of Fig.~\ref{fig:arch}, counts range from 178,026 to 186,494. Figure~\ref{fig:pyramid} shows how additional capacity first reaches sparse contours, then fills in neighboring detail.

\section{Separating placement from refinement}
\begin{table*}[t]
\caption{\textbf{Allocation at a fixed foreground budget.} All policies select 1,450,400 Gaussians from the same DGGT candidates in each of 202 Waymo first windows ($S=8$). Gap is FORA minus the row's PSNR in dB. Wins count scenes favoring FORA.}
\label{tab:policies}\centering\small\setlength{\tabcolsep}{3.5pt}\renewcommand{\arraystretch}{1.10}
\begin{tabular*}{\linewidth}{@{\extracolsep{\fill}}lrrrrrr@{}}
\toprule
&\multicolumn{3}{c}{Reconstruction}&\multicolumn{3}{c}{Temporal interpolation}\\
\cmidrule(lr){2-4}\cmidrule(lr){5-7}
Policy&PSNR&Gap&Wins&PSNR&Gap&Wins\\
\midrule
Uniform rounds & 31.0429 & 1.4998 & 201 & 28.1112 & 0.1618 & 186 \\
Edges & 32.1685 & 0.3742 & 165 & 28.2106 & 0.0625 & 152 \\
Residual & 32.5085 & 0.0341 & 149 & 28.2534 & 0.0197 & 167 \\
Residual + cues & 32.5177 & 0.0250 & 151 & 28.2599 & 0.0132 & 161 \\
Explicit rule & 32.5203 & 0.0223 & 188 & 28.2727 & 0.0004 & 103 \\
\midrule
\textbf{FORA} & \textbf{32.5426} & -- & -- & \textbf{28.2731} & -- & -- \\
\bottomrule
\end{tabular*}
\end{table*}
\begin{table*}[t]
\caption{\textbf{Where temporal support changes the allocation.} We pool retained pixels from 202 first windows and split at $a_i=0.12$. $\bar n$ is the mean FORA count. Gains are $10\log_{10}(\mathrm{SSE}_{\mathrm{control}}/\mathrm{SSE}_{\mathrm{FORA}})$ in dB. We average shuffled squared error over three seeds. The last two columns isolate the multiplier $(1+1/v_i)$ with support still available to the CNN.}
\label{tab:bands}\centering\small\setlength{\tabcolsep}{3pt}\renewcommand{\arraystretch}{1.10}
\begin{tabular*}{\linewidth}{@{\extracolsep{\fill}}llrrrrr@{}}
\toprule
\multicolumn{4}{c}{Source observations}&\multicolumn{1}{c}{vs.\ shuffle}&\multicolumn{2}{c}{Support multiplier}\\
\cmidrule(lr){1-4}\cmidrule(lr){5-5}\cmidrule(lr){6-7}
Edge&Support $v_i$&Pixels (M)&$\bar n$&Gain (dB)&$\Delta\bar n$&Gain (dB)\\
\midrule
Strong & $[1,3)$ & 15.98 & 2.16 & $+2.86$ & $+0.166$ & $+0.161$ \\
 & $[3,6)$ & 11.88 & 1.78 & $+2.63$ & $-0.068$ & $-0.080$ \\
 & $[6,8]$ & 16.48 & 1.59 & $+2.70$ & $-0.090$ & $-0.224$ \\
\midrule
Weak & $[1,3)$ & 39.52 & 1.29 & $+0.70$ & $+0.069$ & $+0.188$ \\
 & $[3,6)$ & 60.25 & 1.13 & $+0.40$ & $-0.020$ & $-0.128$ \\
 & $[6,8]$ & 84.46 & 1.09 & $+0.49$ & $-0.022$ & $-0.196$ \\
\bottomrule
\end{tabular*}
\end{table*}

\subsection{Matched selection rules}
Uniform rounds fill each tier before the next, randomizing the last partial tier with seed 13. Three alternatives prioritize $a_i$, $e_i$, or $e_i(1+0.35a_i+0.25p_i)$. Each uses the same decreasing logarithmic schedule with $g=0$. The explicit rule adds temporal support. All comparisons fix learned attributes, masks, the total count and the renderer. Figure~\ref{fig:policy} shows matched details.

\para{Residual ranking closes most of the gap}
In Table~\ref{tab:policies}, FORA gains 1.500\,dB over uniform rounds on reconstruction, but only 0.034\,dB over residual ranking. On interpolation the corresponding differences are 0.162 and 0.020\,dB. The explicit rule reaches 28.2727\,dB against 28.2731\,dB for FORA. The difference of $0.0004$\,dB has a 95\% interval of $[-0.001,0.002]$\,dB. These results identify the preview residual as a strong predictor of where trained extra candidates will help.
\begin{table}[t]
\caption{\textbf{Frozen DGGT interventions.} PSNR in dB. The 202-scene rows cover each scene's first window. The 24-scene rows use a fixed subset. Each window scores eight reconstruction or seven interpolation frames. Each refinement starts from the three-head control.}
\label{tab:ablation}
\centering\small\setlength{\tabcolsep}{3pt}\renewcommand{\arraystretch}{1.13}
\begin{tabular*}{\linewidth}{@{\extracolsep{\fill}}rlrr@{}}
\toprule Scenes&Variant&Recon.&Interp.\\
\midrule
202 & DGGT & 29.044 & 26.915 \\
 & Three heads & 30.385 & 27.977 \\
 & Full FORA & 32.543 & 28.273 \\
\midrule
24 & Shuffled heads & 29.631 & 28.021 \\
 & Three heads & 29.910 & 28.001 \\
 & + position & 30.868 & 28.076 \\
 & + color & 30.097 & 28.015 \\
 & + both & 31.450 & 28.102 \\
 & Rule only & 31.791 & 28.307 \\
 & Full FORA & 31.820 & 28.314 \\
\bottomrule
\end{tabular*}
\end{table}

\subsection{Holding the count histogram fixed}
On 24 evenly spaced Waymo scenes, we shuffle positive counts at retained locations (seed 13) and score the first four sources per scene. The explicit rule beats its shuffle by 1.465, 0.876, 0.877 and 0.680\,dB for DGGT, \mbox{STORM}, UniSplat and ADGaussian. Learned modulation adds 0.030, 0.012, 0.021 and 0.035\,dB. All variants share trained attributes.

\para{First windows of all 202 scenes}

We shuffle FORA counts on DGGT across retained sites in each of the 202 first windows, fixing attributes and sky. Averaging PSNR over seeds 13, 29 and 47, FORA gains 1.624\,dB on reconstruction and 0.151\,dB on interpolation. The paired 95\% intervals are $[1.534,1.715]$ and $[0.127,0.175]$\,dB. FORA wins in 201 and 186 scenes, respectively. Strong edges with $v_i<3$ receive 2.16 slots on average and gain 2.86\,dB over shuffling (Table~\ref{tab:bands}). 

\subsection{Allocations across frames}
\para{Count relative to DGGT}
For source $s$, write $G_s$ for the original DGGT foreground count and $N_s=\sum_u n_{s,u}$ for the FORA count. In Fig.~\ref{fig:distribution}, the first two crops gain 6,651 and 8,964 Gaussians. Additions concentrate on the car's outline and on window frames. These changes compare systems with different foreground totals. Figure~\ref{fig:local} compares the same regions under a fixed window budget.

\para{Net balance relative to an equal share}
At the default unsaturated budget $B^\star=SHW$, let $L_s$ denote retained positions. Define the per-frame balance $T_s=N_s-HW$. The extra count decomposes as
\begin{equation}
N_s-L_s=\underbrace{HW-L_s}_{\text{masked or released}}+T_s,\quad
\sum_s T_s=0 .
\end{equation}
A positive $T_s$ indicates a net draw from the rest of the window. The ranking does not pair a donor with a recipient. In scene 048 at $t=27$, masking frees 50,050 slots and $T_s=-5{,}088$, leaving 44,962 extra candidates. The count still rises by 45,722 over DGGT because FORA retains 760 more sites. Scene 010 draws 8,528 slots beyond its equal share (Table~\ref{tab:account}).

\para{Contribution at rendering time}
The negative balance in 048 coexists with substantial support from neighboring frames. They supply $47.9\%$ of the rendered foreground weight (Fig.~\ref{fig:origin}). We measure each source's contribution by compositing an indicator color. For primitive $k$ ordered front to back, its pixel weight is $\alpha_k\prod_{j<k}(1-\alpha_j)$. We divide the sum for one source by the total foreground weight.

\subsection{Effect of temporal support}
We keep support available to the CNN and vary the multiplier in Eq.~\eqref{eq:score}. At strong edges the change is $+0.161$\,dB for $v_i<3$ (95\% interval $[0.144,0.179]$) and $-0.224$\,dB for $v_i\geq6$ ($[-0.258,-0.191]$). Relative to quotas proportional to each frame's retained count, global selection moves 9,147 slots to the first frame on average. It gains 0.092\,dB there but loses 0.006\,dB over the window.

\subsection{Refining the selected primitives}
The three-head control keeps the additional candidates and explicit ranking, removes local refinements and restores the original sky and dynamic branches. It gains 1.34\,dB over DGGT in reconstruction but trails FORA by 2.16\,dB (Table~\ref{tab:ablation}). We isolate jointly trained heads at inference.

With this assignment fixed on 24 scenes, restoring position adds 0.958\,dB and color adds 0.187\,dB. Restoring both adds 1.540\,dB on reconstruction but only 0.101\,dB on interpolation. Rule only disables learned gain modulation while retaining all other trained branches.

Against its own shuffle, the three-head control gains 0.279\,dB on reconstruction (95\% interval $[0.112,0.417]$). Its interpolation effect is uncertain at $-0.020$\,dB with interval $[-0.131,0.058]$.

\para{Interaction with frame quotas}
The support multiplier and joint ranking can be switched independently. With joint ranking, restoring support improves interpolation by 0.0130\,dB (95\% interval $[0.0094,0.0171]$). Even with fixed frame quotas it gives 0.0123\,dB ($[0.0085,0.0167]$). With the multiplier active, switching from quotas to joint ranking changes interpolation by $-0.0014$\,dB ($[-0.0029,0.0002]$). The benefit of support thus persists when frames cannot exchange capacity.

\newpage
\section{Discussion and Limitations}
\para{Sources of improvement}
Table~\ref{tab:policies} shows that the largest placement gain comes from identifying source errors. The difference between residual ranking and FORA is small on average. Table~\ref{tab:bands} reveals a redistribution that the mean conceals. Support favors boundaries with few reliable observations while sacrificing detail at well-supported ones. These results suggest a practical use for the multiplier when recovering briefly visible details matters more than maximizing average source fidelity.

\para{Sky coverage}
On DGGT, Waymo reconstruction gains rise from 1.14 to 2.46, 3.63, and 7.00\,dB across quartiles of increasing sky fraction. In first reconstruction windows, masking supplies 97.1\% of extra slots and redundancy checks supply 2.9\%. The adapted sky renderer can also directly reduce error. With the same trained branches, using half of the extra slots recovers 1.96 of the 2.37\,dB gain over one slot per retained pixel (Table~\ref{tab:frontier}).

\para{Scope of the controls}
The controls use features learned jointly with our rule. Training each policy from scratch could change the ranking. The first-window protocol also emphasizes sequence boundaries (Table~\ref{tab:timing}). Resampling scenes captures no training-seed variation. Matching the active count does not match runtime or peak memory, since FORA still computes a preview and predicts unused candidates.

\section{Conclusion}
FORA assigns a shared Gaussian budget across time using source reconstruction errors and depth-consistent support. The four Waymo integrations improve mean PSNR, and DGGT transfers to nuScenes. Much of the placement benefit follows from preview error alone. Accounting for temporal support shifts detail toward poorly observed boundaries, with measurable losses at well-supported ones. This trade-off suggests adapting the support penalty to the expected value of a new observation.
\clearpage
\begingroup
\fontsize{8.65}{9.85}\selectfont
\let\OriginalRefs\thebibliography
\renewcommand{\thebibliography}[1]{%
  \OriginalRefs{#1}\setlength{\itemsep}{2.5pt plus .3pt minus .2pt}%
  \setlength{\parsep}{0pt}\setlength{\parskip}{0pt}}

\endgroup
\clearpage\onecolumn\appendix
\setlength{\parindent}{0pt}
\captionsetup{hypcap=false}
\newcommand{\tpanel}[1]{\begin{minipage}{\linewidth}\centering\small\renewcommand{\arraystretch}{1.14}\captionof{table}{#1}}
\begin{center}{\Huge\bfseries Appendix}\end{center}
\section{Full-frame reconstructions}
\par\noindent\begin{minipage}{\linewidth}\centering
\includegraphics[width=0.97\linewidth]{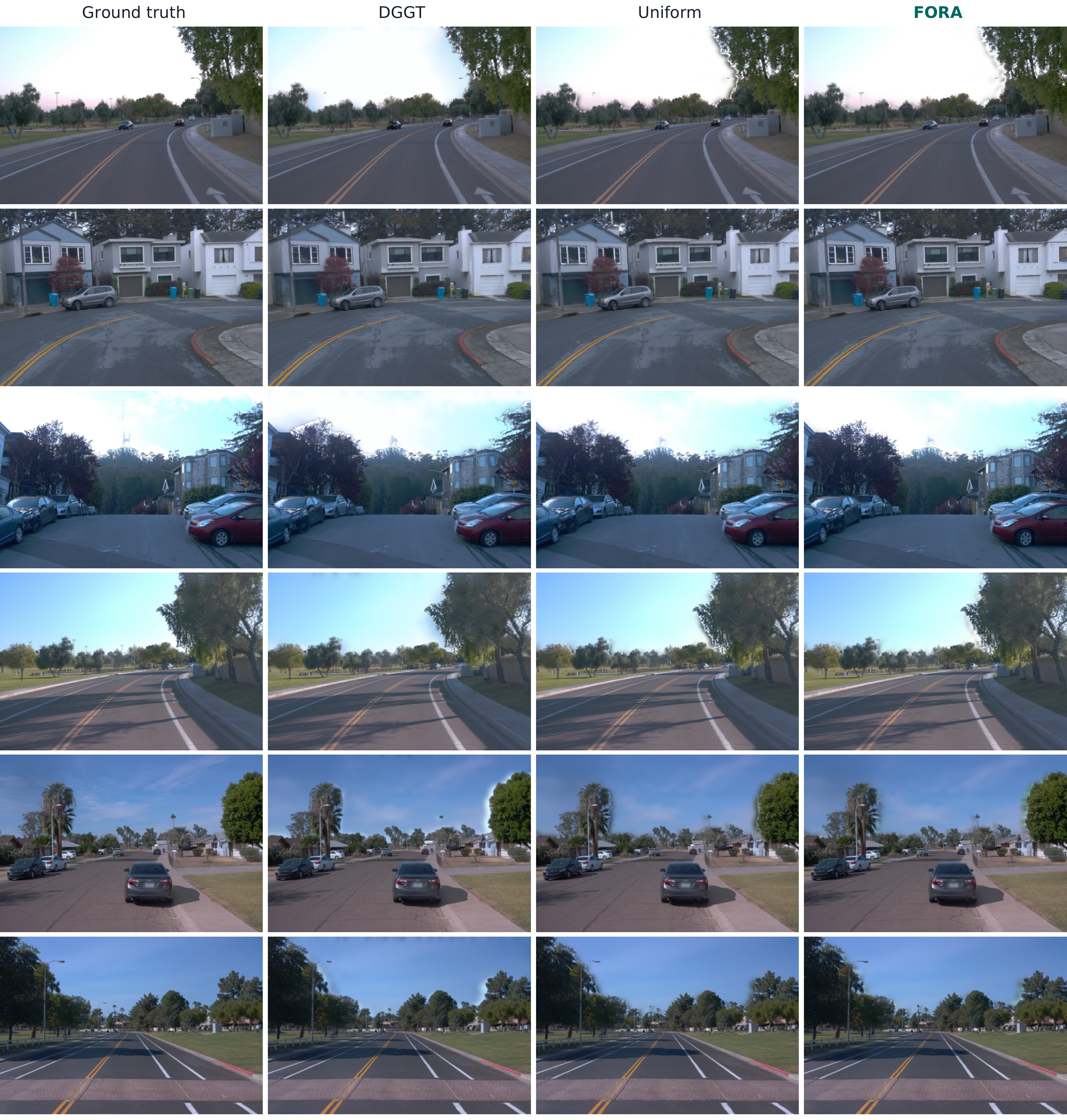}
\captionof{figure}{\textbf{Waymo reconstruction at $S=8$.} Each row shows one complete source view. Uniform and FORA share the same DGGT candidates, retention mask and sky branch. Compare the silhouettes, tree canopies and road boundaries across the middle columns.}\label{fig:additional}
\end{minipage}\par
\medskip
\para{How we selected images}
For Figs.~\ref{fig:additional} and~\ref{fig:extra_views} we searched the first window of each scene. We retained frames with FORA PSNR between 25.5 and 36\,dB, ranked each scene by its largest improvement over uniform allocation and inspected 20 reconstruction and eight interpolation candidates. We show six examples per task. These selections emphasize visible differences. Table~\ref{tab:policies} includes all 202 scenes.
\clearpage
\section{Interpolation at unobserved times}
\par\noindent\begin{minipage}{\linewidth}\centering
\includegraphics[width=1\linewidth]{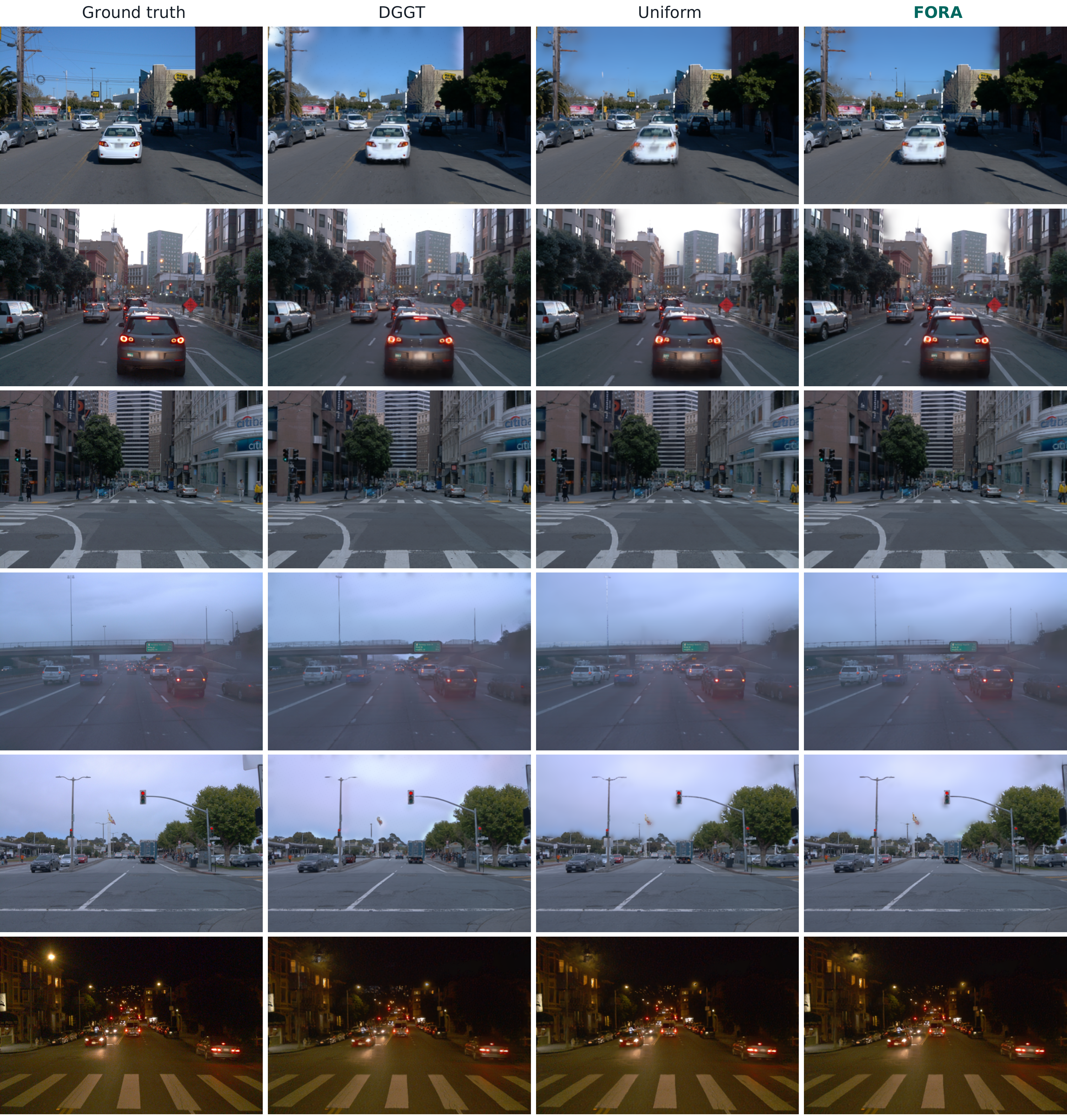}
\captionof{figure}{\textbf{Held-out Waymo images.} The first column is used only for evaluation. All three renderings use the same source times. The full DGGT baseline differs from the two adapted systems in candidate attributes and sky appearance as well as foreground counts.}\label{fig:extra_views}
\end{minipage}\par
\medskip
\para{Why the two contrasts differ}
The third row of Fig.~\ref{fig:teaser} shows the white car in scene 123 (Fig.~\ref{fig:common}). Both adapted renderers recover the white car. For the last row we inspected 14 additional held-out views and selected a rear window in scene 064 where the two policies visibly differ. FORA reduces ghosting around the window and the center brake light. A source residual can expose poorly represented geometry but cannot measure the appearance of a surface first revealed at the target time.
\clearpage
\section{When extra Gaussians help and when they do not}
\par\noindent\begin{minipage}{\linewidth}\centering
\includegraphics[width=1\linewidth]{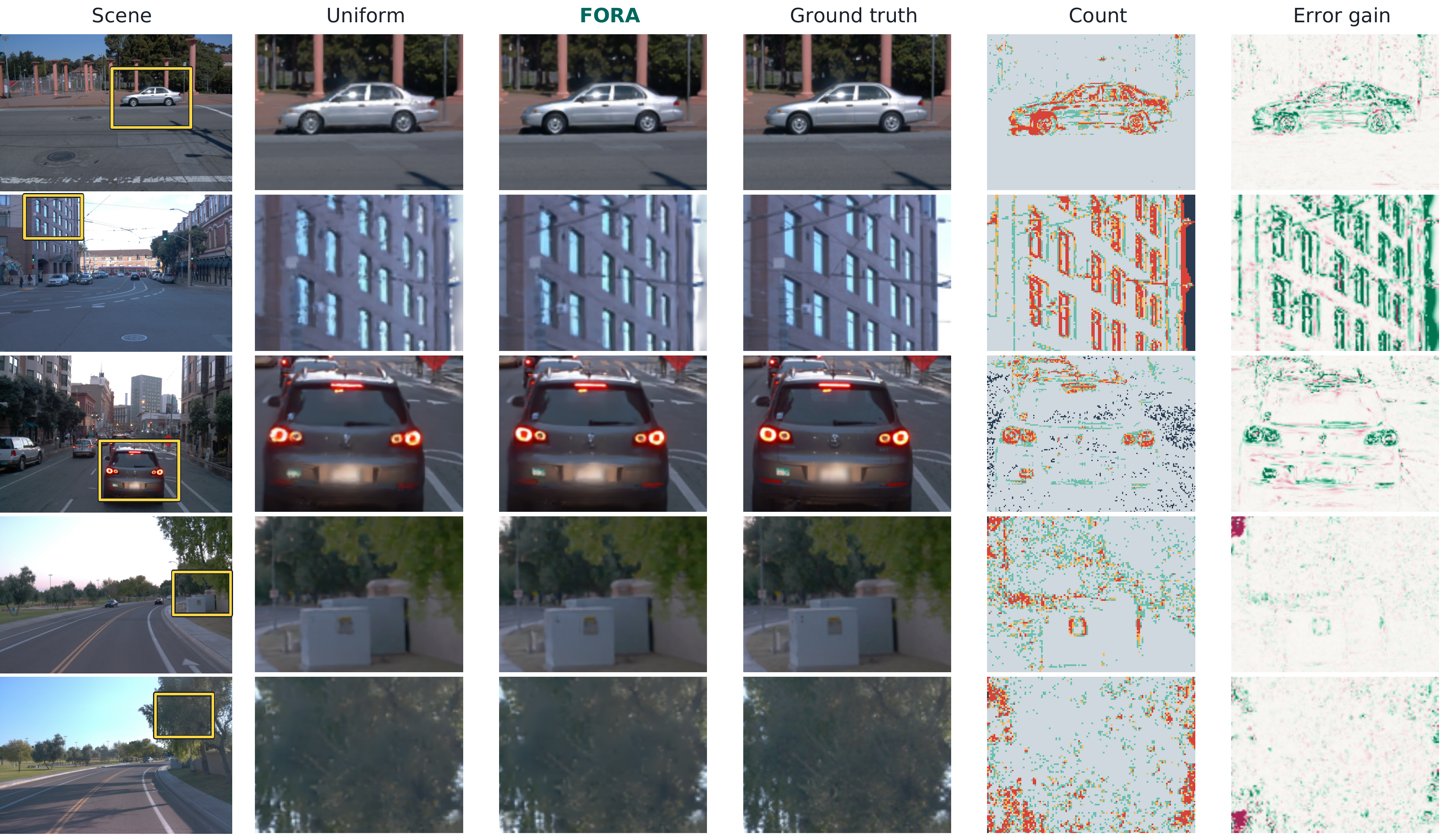}
\captionof{figure}{\textbf{Allocation and error in the same crop.} The count map shows FORA's zero to four source candidates using the palette of Fig.~\ref{fig:arch}. Green denotes a reduction in mean absolute RGB error relative to Uniform and magenta an increase. The scale saturates at $\pm0.10$ on $[0,1]$ RGB.}\label{fig:local}
\end{minipage}\par
\medskip
\para{A controlled comparison}
The first three crops repeat regions in Fig.~\ref{fig:distribution}. The last two were chosen for a local loss. The same number of candidates is selected over each window, although the count can change within a crop. In the foliage of scene 090, 469 more Gaussians coincide with a loss of 0.87\,dB. The renderer blends overlapping projections, so the count at one pixel does not determine its final error.
\bigskip

\tpanel{\textbf{Source counts and reconstruction in Fig.~\ref{fig:local}.} We compute these local PSNR values from the displayed 8-bit images. The reported benchmark scores use the original evaluation outputs.}\label{tab:local}
\begin{tabular*}{.94\linewidth}{@{\extracolsep{\fill}}llrrrrr@{}}
\toprule
&&\multicolumn{2}{c}{Gaussians in crop}&\multicolumn{3}{c}{PSNR (dB)}\\
\cmidrule(lr){3-4}\cmidrule(lr){5-7}
Scene&Detail&Uniform&FORA&Uniform&FORA&Change\\
\midrule
177&Car&25,836&29,883&29.84&33.35&$+3.51$\\
021&Windows&13,780&20,579&19.26&26.00&$+6.75$\\
184&Tail lights&25,012&26,736&27.18&31.09&$+3.91$\\
004&Roadside cabinet&16,927&16,486&35.47&32.19&$-3.29$\\
090&Foliage&17,005&17,474&32.10&31.23&$-0.87$\\
\bottomrule\end{tabular*}\end{minipage}
\bigskip
\para{Two different baselines}
In the first crop FORA adds 6,651 Gaussians relative to the original DGGT and 4,047 relative to Uniform. The first comparison includes differences in the retained sites and the foreground budget. The second measures where the trained model spends the same total.
\clearpage
\section{Selection rules under a common budget}
\par\noindent\begin{minipage}{\linewidth}\centering
\includegraphics[width=0.93\linewidth]{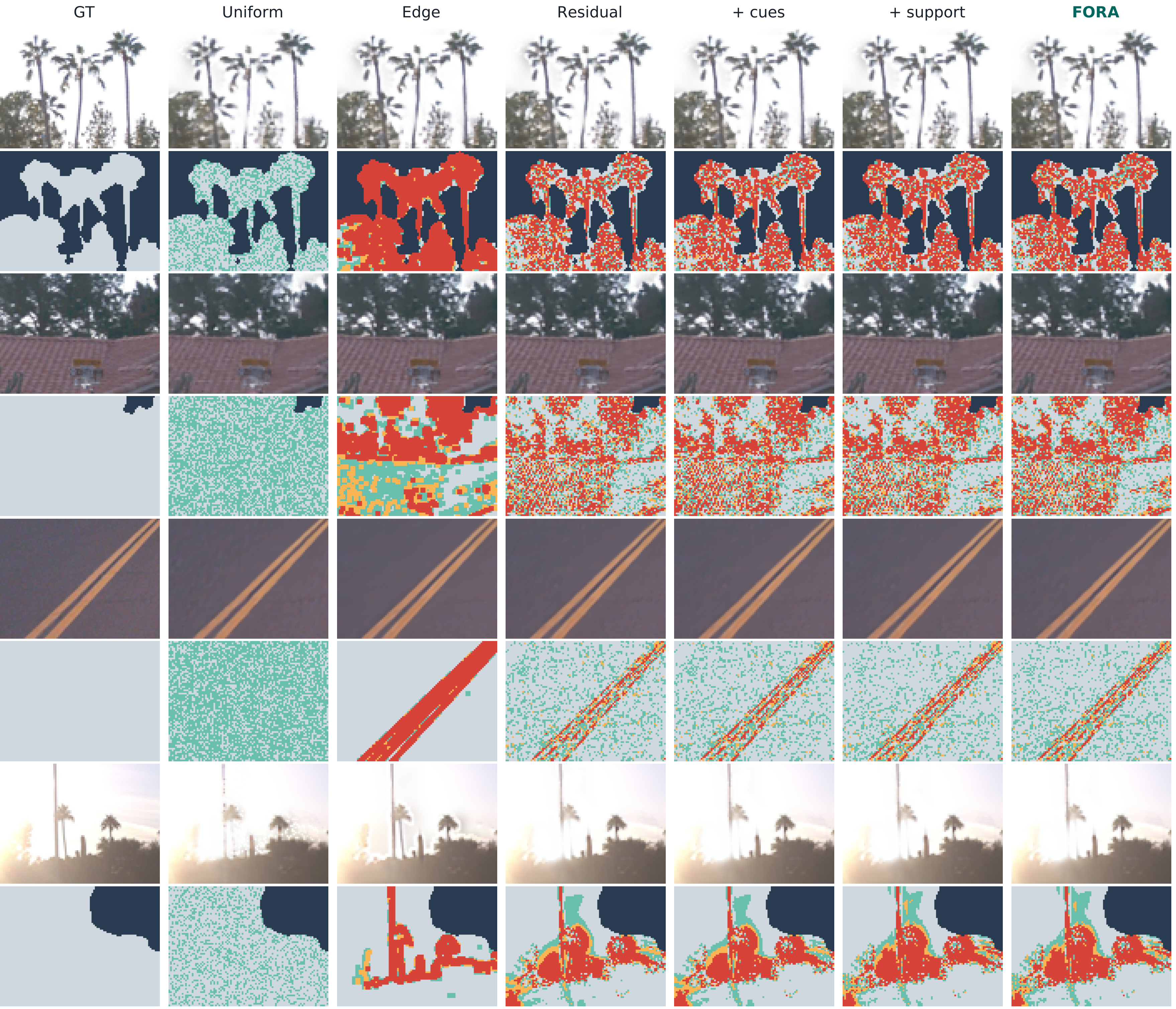}
\captionof{figure}{\textbf{A view of each policy in Table~\ref{tab:policies}.} Each render sits above its source count map. The left column pairs ground truth with the original DGGT count. The two columns preceding FORA add spatial and motion cues to the residual, then the support multiplier.}\label{fig:policy}
\end{minipage}\par
\medskip
\para{Local trade-offs}
The edge rule concentrates 14,706 candidates on the palm fronds and reaches 27.44\,dB. FORA spends 11,377 there and reaches 26.66\,dB. Edge ranking performs less well across complete images. Its gap to FORA narrows as the fraction of extra slots increases.
\medskip
\par\noindent\begin{minipage}{\linewidth}\centering
\includegraphics[width=1\linewidth]{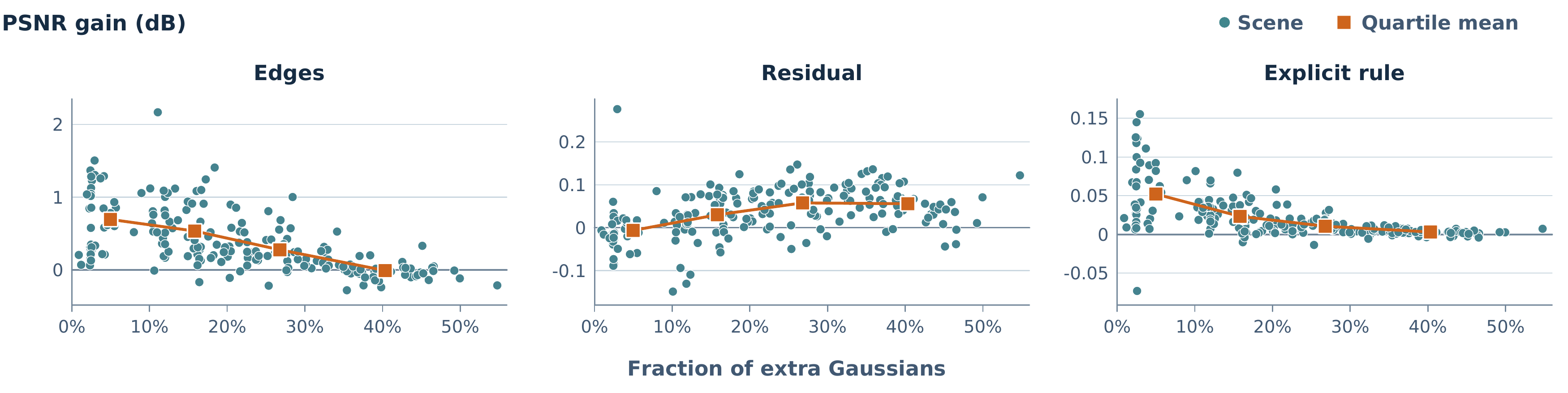}
\captionof{figure}{\textbf{Variation across scenes.} Each point compares FORA to the indicated control on the first reconstruction window. The three vertical scales differ. The mean gain over edges falls from 0.694 to $-0.008$\,dB between the lowest and highest quartiles of extra capacity.}\label{fig:compete}
\end{minipage}\par
\clearpage
\section{Varying the budget and accounting for each frame}
\par\noindent\begin{minipage}{\linewidth}\centering
\includegraphics[width=1\linewidth]{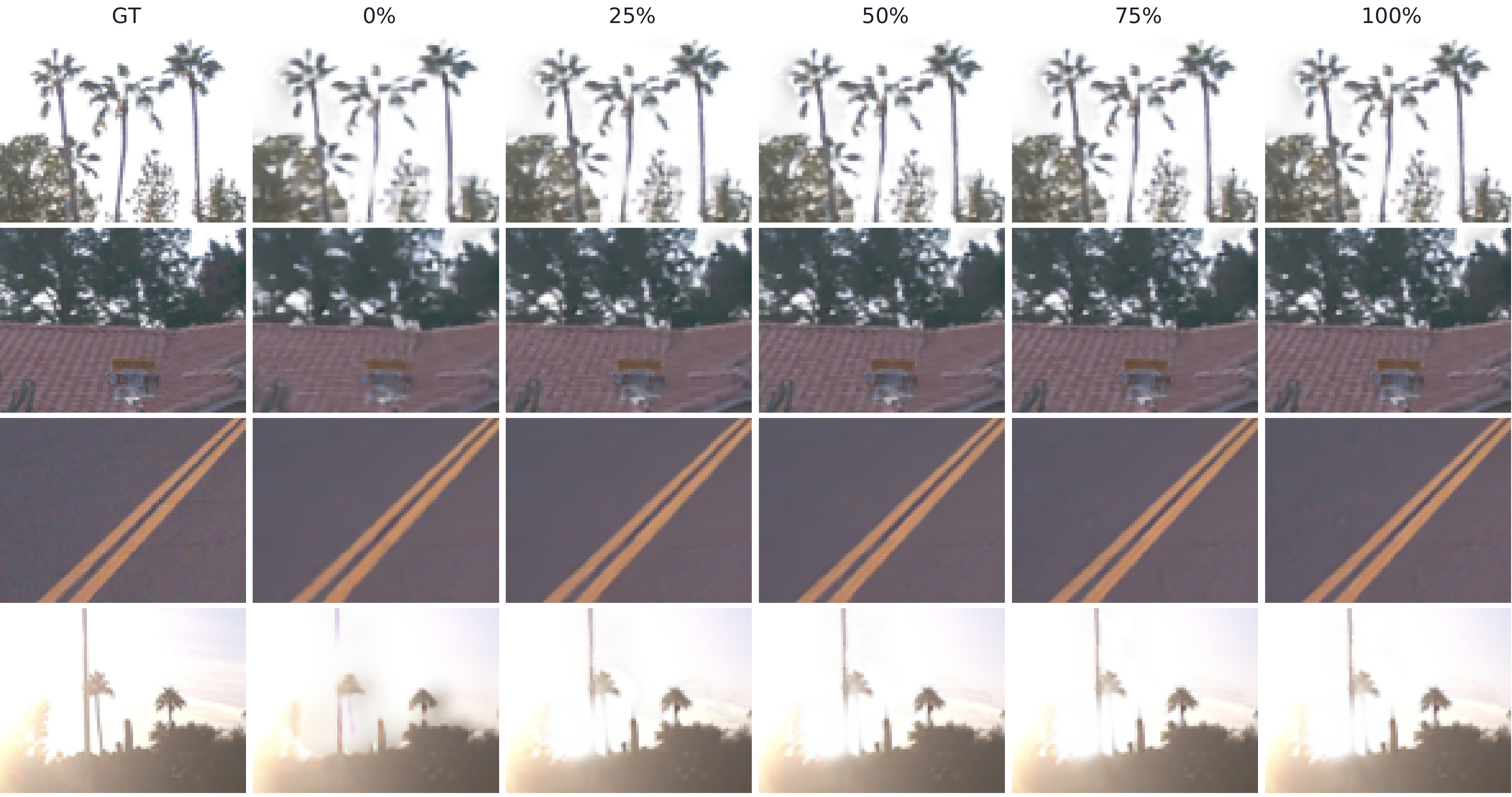}
\captionof{figure}{\textbf{The same trained model at five budgets.} Percentages give the fraction of optional increments used after reserving one primitive at each retained site. At 0\% the model still renders its base candidates.}\label{fig:budgetimage}
\end{minipage}\par
\medskip

\tpanel{\textbf{Capacity sweep on 202 first windows.} Mean active foreground counts per window and mean PSNR in dB. The two tasks use different source images, so their retained counts differ slightly.}\label{tab:frontier}
\begin{tabular*}{.96\linewidth}{@{\extracolsep{\fill}}llrrrrr@{}}
\toprule
Task & Quantity & 0\% & 25\% & 50\% & 75\% & 100\%\\
\midrule
Reconstruction&Count&1,131,519&1,211,239&1,290,960&1,370,680&1,450,400\\
&PSNR&30.173&31.725&32.130&32.374&32.543\\
\midrule
Interpolation&Count&1,132,260&1,211,795&1,291,330&1,370,865&1,450,400\\
&PSNR&28.013&28.194&28.237&28.260&28.273\\
\bottomrule\end{tabular*}\end{minipage}
\bigskip
\para{Where the capacity comes from}
At full budget each frame has a nominal share of $518\times350=181{,}300$ slots. The retained sites consume $L_s$ of them. The ranking decides how many increments the frame receives. Its net balance $T_s$ can be negative even when it gains many candidates relative to DGGT.
\medskip

\tpanel{\textbf{Frame balance and rendering weight in Fig.~\ref{fig:origin}.} The last column measures the fraction of foreground compositing weight supplied by all other frames. The source counts refer to the indicated frame only.}\label{tab:account}
\begin{tabular*}{.96\linewidth}{@{\extracolsep{\fill}}lrrrrrrr@{}}
\toprule
Scene & $t$ & DGGT $G_s$ & Retained $L_s$ & $HW-L_s$ & Net $T_s$ & FORA $N_s$ & Others\\
\midrule
048&27&130,490&131,250&50,050&$-5,088$&176,212&47.9\%\\
130&13&116,854&117,100&64,200&$-526$&180,774&60.6\%\\
010&1&109,201&109,800&71,500&$+8,528$&189,828&58.1\%\\
\bottomrule\end{tabular*}\end{minipage}

\clearpage
\section{Source assignments and motion}
\par\noindent\begin{minipage}{\linewidth}\centering
\includegraphics[width=1\linewidth]{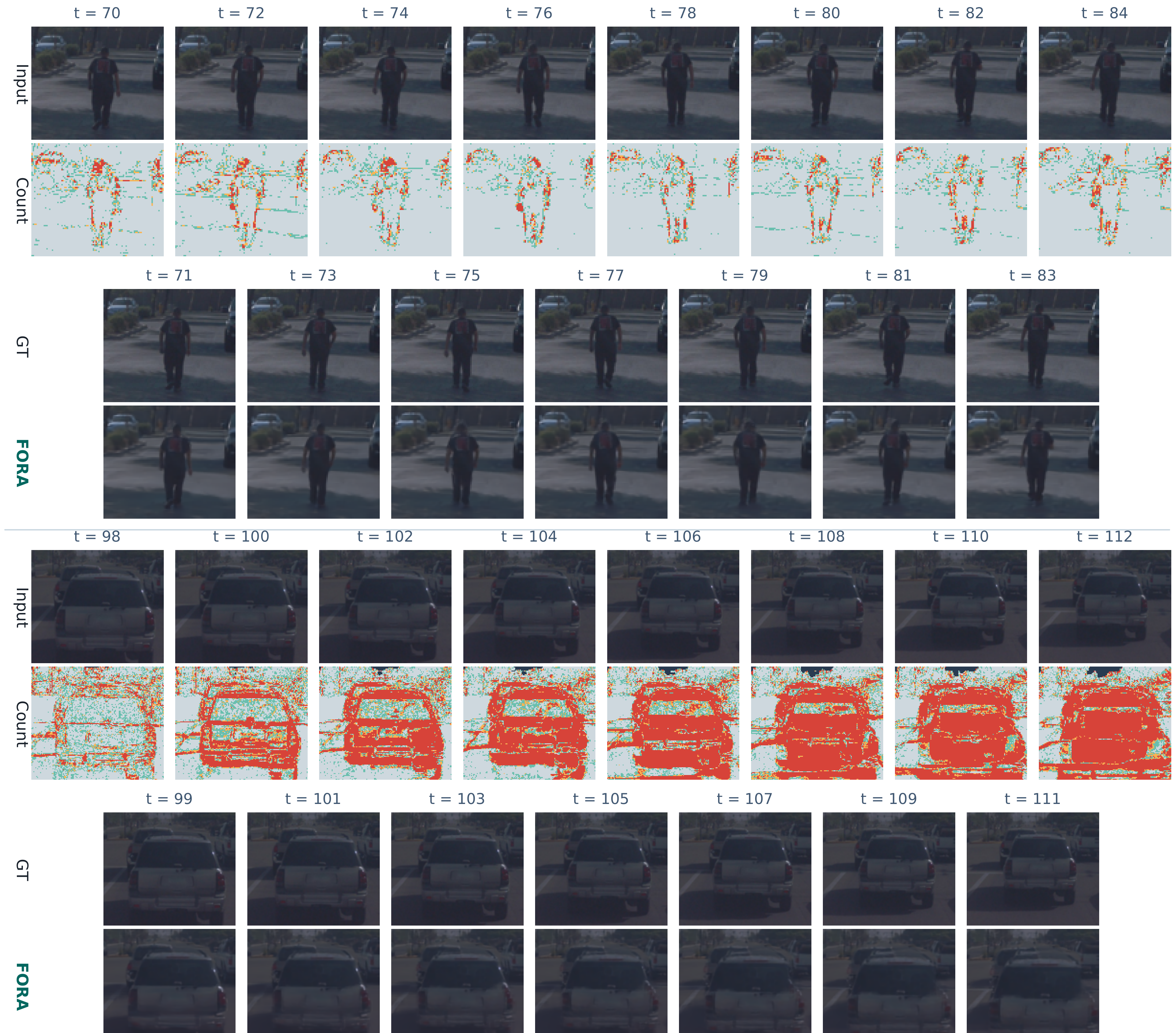}
\captionof{figure}{\textbf{A pedestrian and a pickup in consecutive views.} Within each example the upper pair shows eight source observations and their counts. The lower pair shows seven held-out targets and the corresponding renders. Each target lies between the two input columns that bracket it. The crop stays fixed in image coordinates.}\label{fig:motion}
\end{minipage}\par
\medskip
\para{Window boundaries}
The allocation changes as the pickup fills the crop. A different temporal effect appears across entire windows. Compared with independent quotas proportional to retained sites, a joint ranking favors the first two frames and gives up a small amount of reconstruction accuracy later in the sequence.
\medskip

\tpanel{\textbf{Joint ranking minus proportional quotas.} Means over the first reconstruction window of all 202 scenes. $s$ is the zero-based source index. Changes in active count are rounded to integers.}\label{tab:timing}
\begin{tabular*}{.98\linewidth}{@{\extracolsep{\fill}}lrrrrrrrr@{}}
\toprule
$s$&0&1&2&3&4&5&6&7\\
\midrule
Count&$+9,147$&$+4,086$&$-837$&$-2,233$&$-3,042$&$-3,201$&$-2,714$&$-1,206$\\
\dps{} (dB)&$+.092$&$+.058$&$-.022$&$-.033$&$-.048$&$-.039$&$-.032$&$-.023$\\
\bottomrule\end{tabular*}\end{minipage}
\clearpage
\section{Evidence available at inference}
\par\noindent\begin{minipage}{\linewidth}\centering
\includegraphics[width=0.97\linewidth]{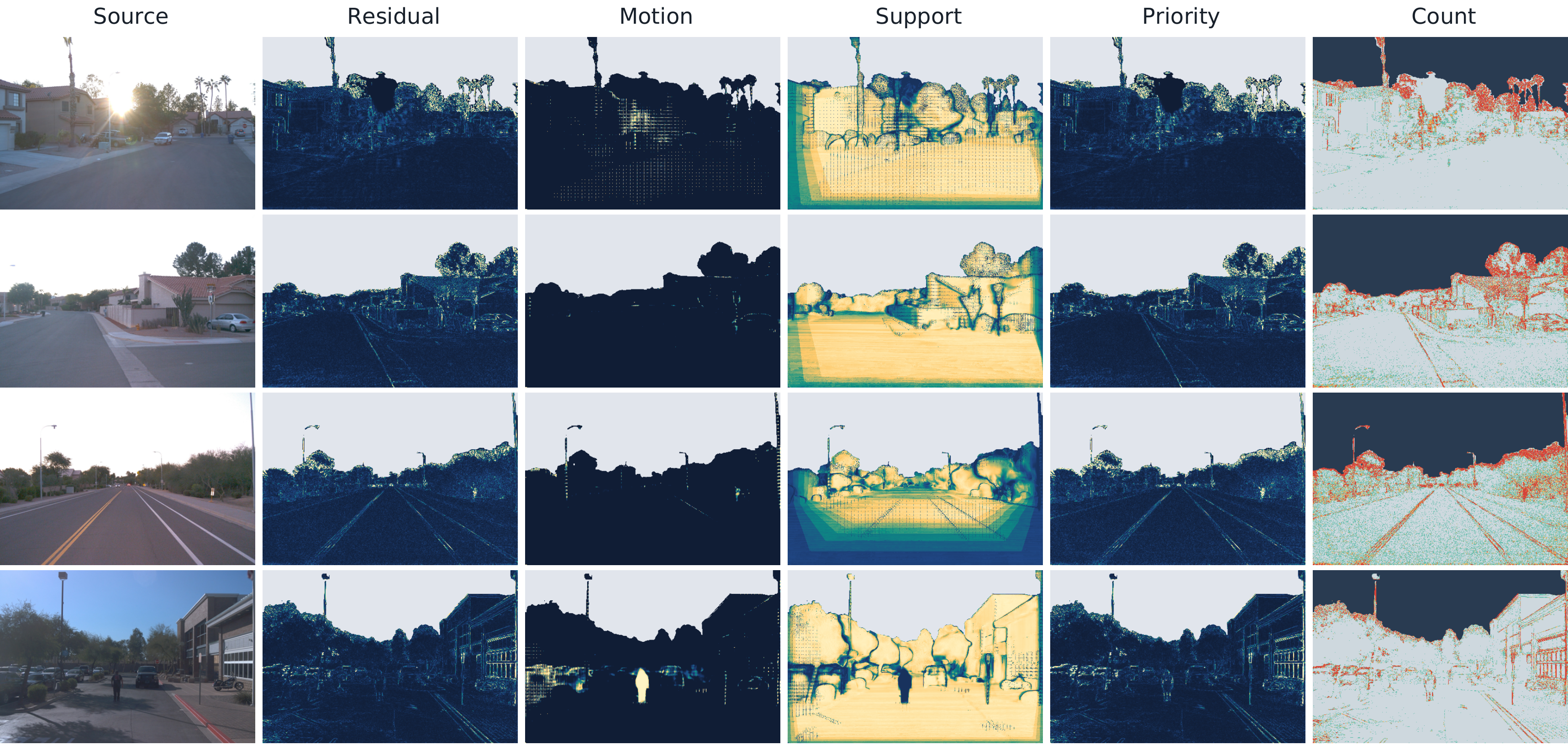}
\captionof{figure}{\textbf{From preview errors to a discrete count.} Dark blue to yellow denotes increasing values. The displayed upper limits for residual, motion probability, effective support and priority are 0.12, 1, 8 and 0.15. Gray masks the sky in these four columns. Count uses the discrete palette in Fig.~\ref{fig:arch}.}\label{fig:evidence}
\end{minipage}\par
\medskip
\para{Source and query coordinates}
The support test examines observations of a source point. Its count belongs to the source pixel that generated it. An interpolated image has no corresponding source count map. At a query time, primitives from different frames may project to the same location and compete through depth ordering and opacity.
\medskip
\par\noindent\begin{minipage}{\linewidth}\centering
\includegraphics[width=0.97\linewidth]{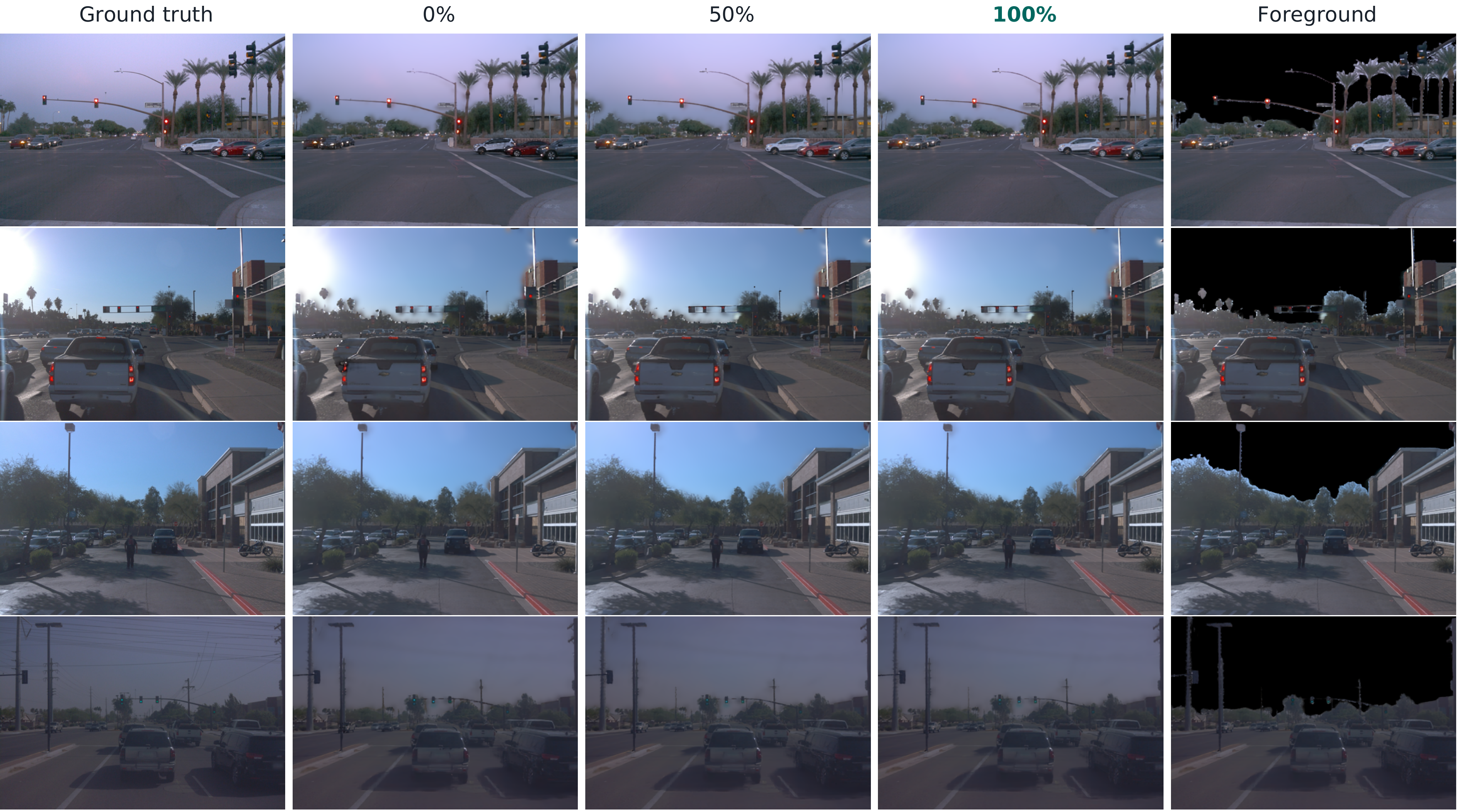}
\captionof{figure}{\textbf{Interpolating with different numbers of candidates.} Rows show Waymo scenes 123, 042, 133 and 140, in that order. The last column isolates the foreground at full budget. No target image enters the preview or ranking.}\label{fig:novel}
\end{minipage}\par
\clearpage
\section{Transfer and the role of the sky}
\par\noindent\begin{minipage}{\linewidth}\centering
\includegraphics[width=1\linewidth]{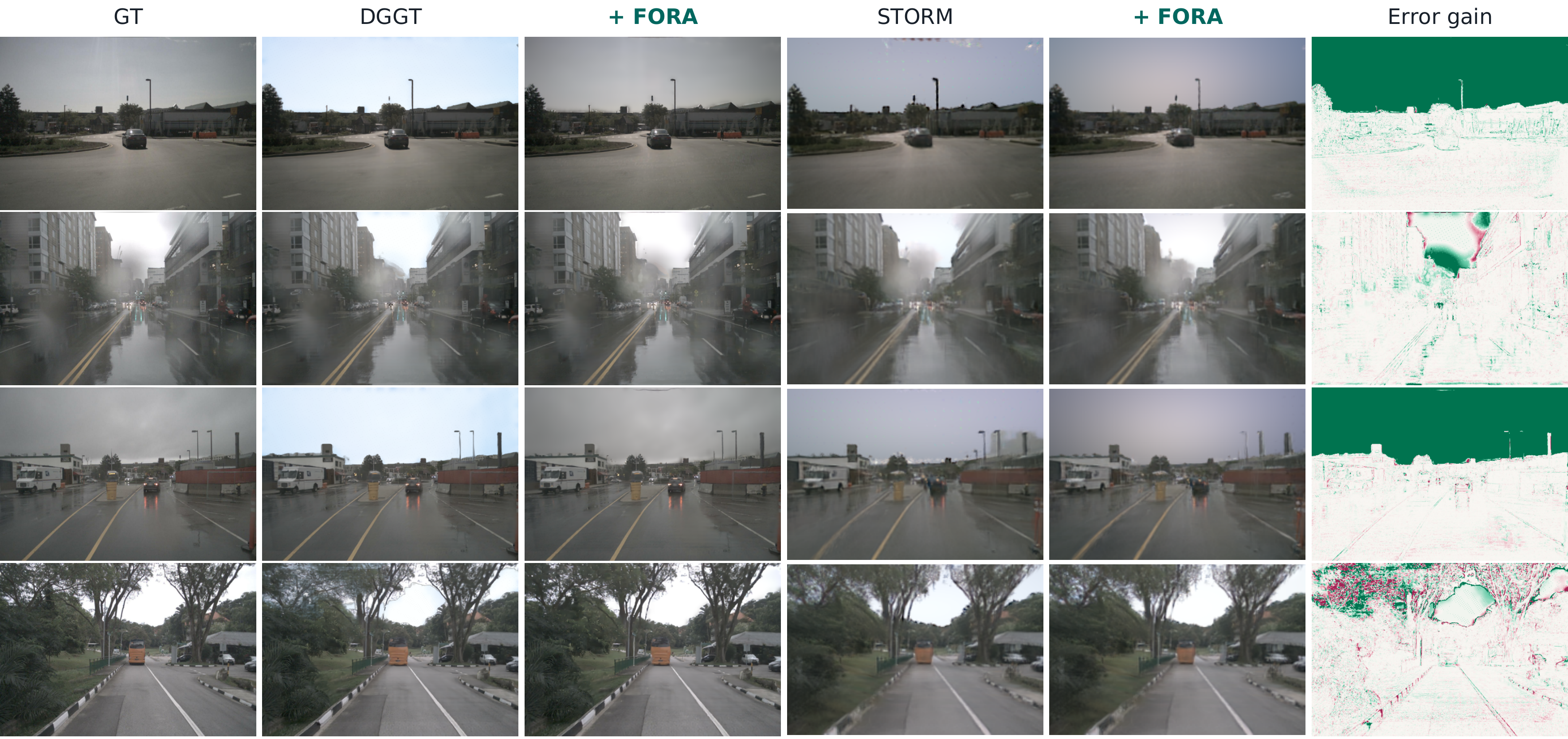}
\captionof{figure}{\textbf{Zero-shot transfer to nuScenes.} Top two rows show reconstruction and bottom two show interpolation. Rows two and four are near the median reconstruction gain and the tenth percentile of interpolation gain for DGGT. In both figures on this page the error map compares DGGT with its FORA integration. Green denotes a decrease and magenta an increase in absolute RGB error, clipped at $\pm0.10$.}\label{fig:zero}
\end{minipage}\par
\medskip
\para{What changes in the sky}
Masking a sky pixel frees capacity for the foreground. The sky branch can independently change its rendered color. In the lower right example below, the sky accounts for 98.5\% of the reduction in squared error. A large full-image gain can therefore coexist with small or mixed changes on the road.
\medskip
\par\noindent\begin{minipage}{\linewidth}\centering
\includegraphics[width=1\linewidth]{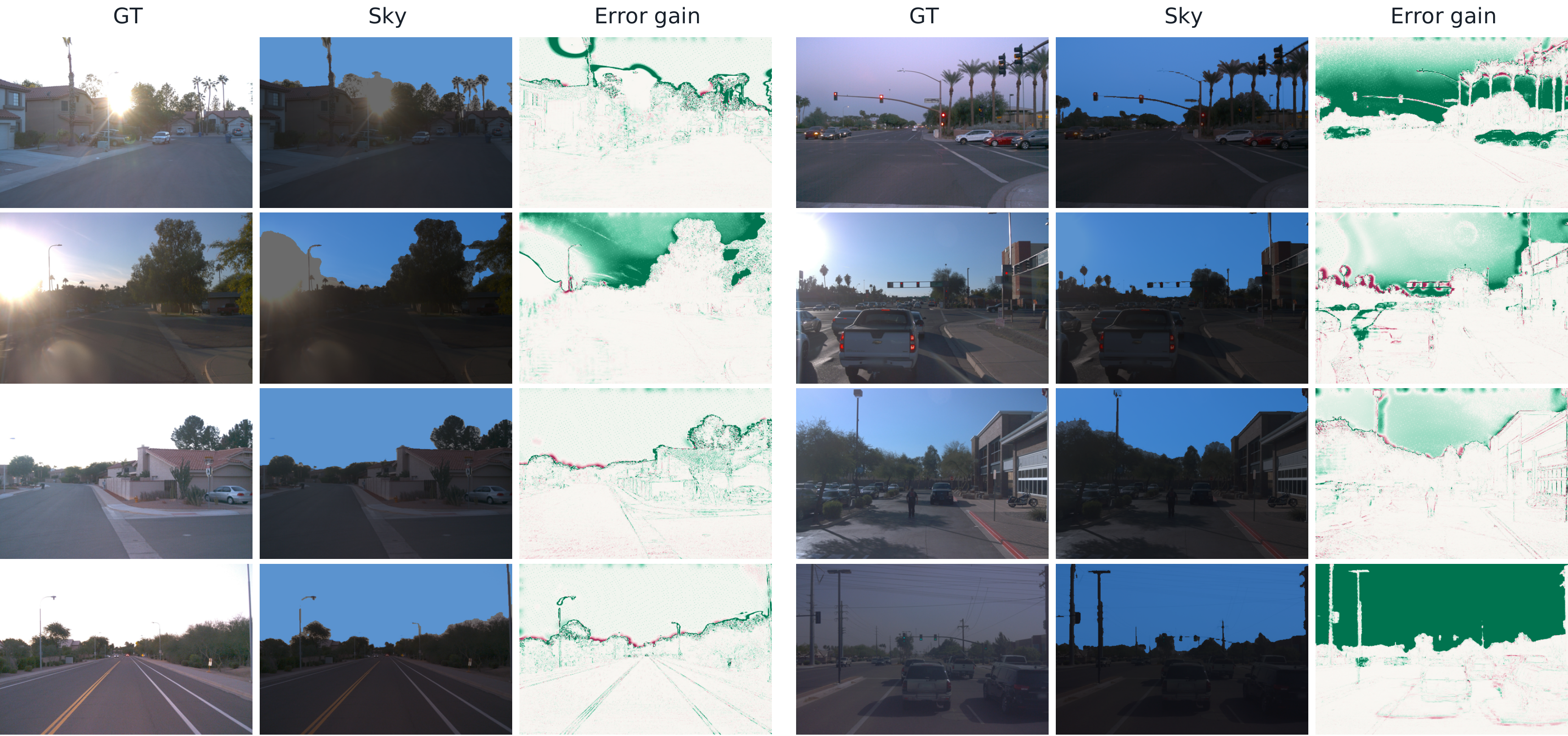}
\captionof{figure}{\textbf{Spatial distribution of error changes on Waymo.} The left block shows reconstructions in scenes 048, 035, 130 and 010. The right block follows the interpolation order in Fig.~\ref{fig:novel}. Blue marks the target sky mask used for post-render analysis.}\label{fig:sky}
\end{minipage}\par

\clearpage
\section{Comparing the same regions across hosts}
\par\noindent\begin{minipage}{\linewidth}\centering
\includegraphics[width=1\linewidth]{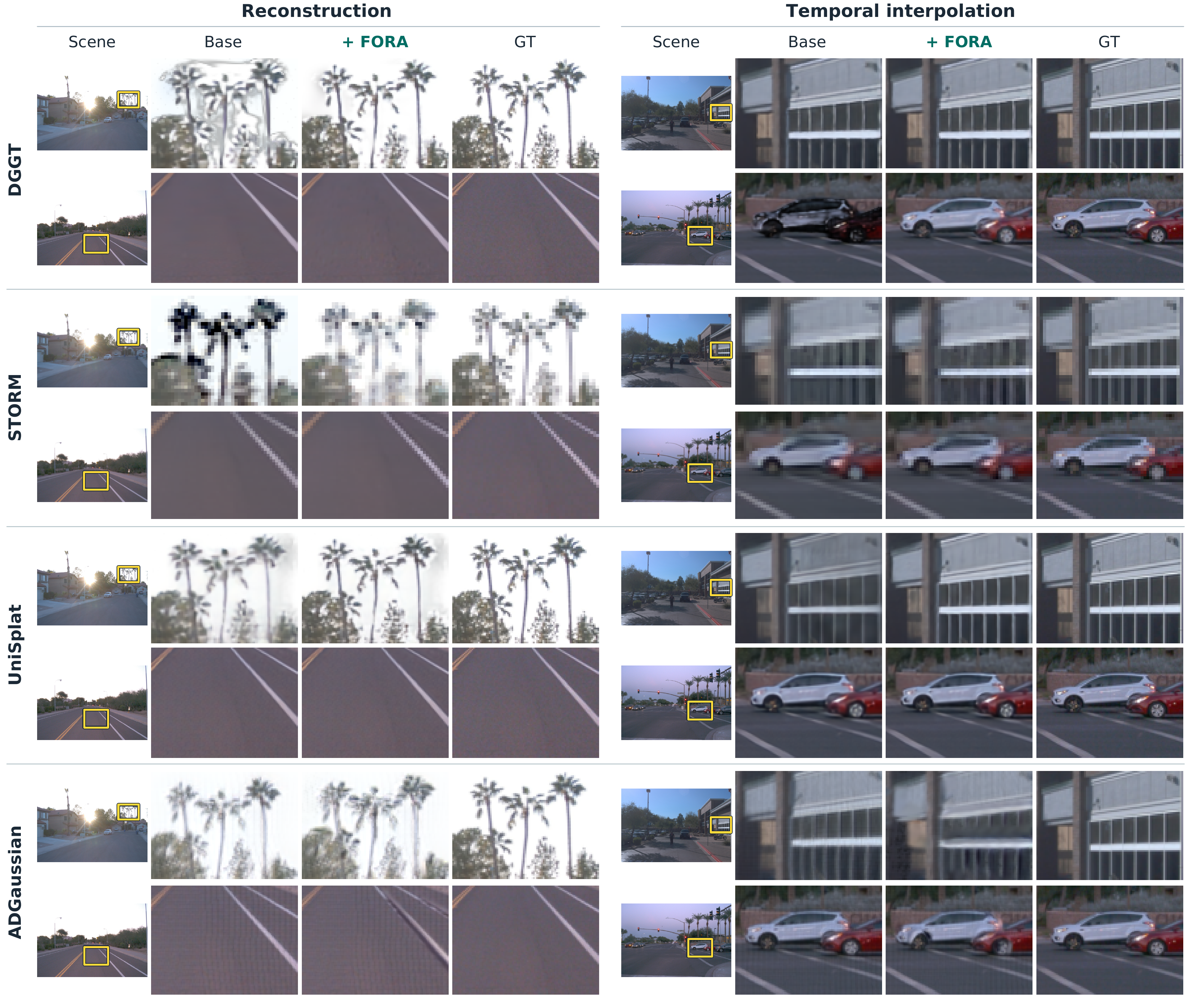}
\captionof{figure}{\textbf{Matched regions on Waymo at $S=8$.} Every two rows repeat the same four queries. We fix the scene, target time and normalized box, then round the box corners to each host's pixel grid. Each triplet uses that host's native reference.}\label{fig:common}
\end{minipage}\par
\medskip
\tpanel{\textbf{Local PSNR change in Fig.~\ref{fig:common}.} We compute the difference in dB between each FORA integration and its own baseline using the displayed 8-bit RGB crops before enlargement. Color marks the largest change in each row.}\label{tab:common}
\setlength{\tabcolsep}{3pt}
\begin{tabular*}{\linewidth}{@{\extracolsep{\fill}}lllrrrr@{}}
\toprule
Task & Scene / frame & Region & DGGT & STORM & UniSplat & ADGaussian\\
\midrule

Recon. & 048 / 27 & Palms & +7.62 & \gain{+8.65} & +3.93 & +3.00 \\
Recon. & 010 / 1 & Lane marking & +0.64 & +2.62 & +0.46 & \gain{+5.68} \\
Interp. & 133 / 79 & Garage windows & +1.58 & +0.48 & \gain{+8.29} & +2.76 \\
Interp. & 123 / 187 & White car & \gain{+13.78} & +2.17 & +0.82 & +1.89 \\

\bottomrule
\end{tabular*}
\end{minipage}
\medskip
\para{How we selected the examples}
For the first row of each host in Fig.~\ref{fig:comparison}, we ranked frames with positive PSNR gains on all four hosts by their geometric mean gain. We also required a lower LPIPS and at least 26\,dB for DGGT with FORA. For the second row, we shortlisted four new scenes per host and task with higher PSNR and SSIM, lower LPIPS and a resulting PSNR of 23--36\,dB. We selected one frame per shortlist and chose crops for visibility. The four regions above illustrate how gains vary with content. They cannot establish a ranking of hosts.
\end{document}